%% file: templateArxiv.tex
\documentclass{article}

\usepackage{PRIMEarxiv}

\usepackage[utf8]{inputenc} 
\usepackage[T1]{fontenc}    
\usepackage{hyperref}       
\usepackage{url}            
\usepackage{booktabs}       
\usepackage[table]{xcolor}
\usepackage{multirow,tabularx}
\usepackage{capt-of}
\usepackage{amsfonts}       
\usepackage{amsmath,amssymb}
\newtheorem{theorem}{Theorem}
\usepackage{algorithm}
\usepackage{algpseudocode}
\usepackage{nicefrac}       
\usepackage{microtype}      
\usepackage{fancyhdr}       
\usepackage{graphicx}       
\graphicspath{{media/}{img/}}

\title{Sharpen-OPSD: Future-Mass-Guided On-Policy Self-Distillation from Sharpened Distributions}

\author{
  Yu Zhang$^{1}$ \qquad Linrui Xu$^{2}$ \qquad Ming Li$^{1,}$\thanks{Corresponding author.}\\[4pt]
  $^{1}$The Chinese University of Hong Kong, Shenzhen \qquad $^{2}$Central South University\\[2pt]
  \texttt{yuzhang14@link.cuhk.edu.cn} \qquad \texttt{minglisai@cuhk.edu.cn}
}

\begin{document}
\maketitle

\input{sections/00_abstract}


\input{sections/01_introduction}
\input{sections/02_preliminaries}
\input{sections/03_method}
\input{sections/04_experiments}
\input{sections/02_related_work}
\input{sections/05_conclusion}

\bibliographystyle{unsrt}
\bibliography{references}

\clearpage
\appendix
\input{sections/appendix}

\input{sections/app_b_distribution}
\input{sections/app_c_budget_hparams}
\input{sections/app_d_cases_ranks}

\input{sections/app_e_dual_coupling}
\input{sections/app_f_compute}
\input{sections/app_g_implementation}

\end{document}

%% file: sections/00_abstract.tex
\begin{abstract}
Raising the probabilities of complete responses under a frozen base model to a power can improve reasoning without reference solutions, verifiers, or external teachers.
On-policy power distillation aims to reproduce this sharpened distribution in a single autoregressive pass, removing the need for search at inference.
A difficulty arises at every unfinished block boundary. The exact probability of a candidate block depends on its local likelihood and on the sum of the powered probabilities of all valid continuations, which we call \emph{future mass}.
Ignoring this term can favor locally likely prefixes that are difficult to extend and misweight the blocks used for distillation.
We show that the forward KL divergence from the sequence-level power distribution decomposes exactly over block boundaries. The prefix marginal and the conditional probability of the next block share a future mass factor.
We introduce \textbf{Sharpen-OPSD}, which estimates this factor online by short-horizon importance sampling under the frozen base model.
As the student extends multiple particles in parallel, the same estimate guides ancestor selection and weights the student-generated blocks along surviving lineages.
This \emph{future-mass dual coupling} gives the two operations distinct roles. Resampling combines future mass with accumulated weights, and a one-step correction preserves the base weighted measure in conditional expectation before normalization. The teacher scores each block using its own likelihood ratio and continuation potential, without accumulated prefix weights.
Across 183 problems from five mathematics competitions, Sharpen-OPSD achieves the highest mean pass@1 on all three backbones, Qwen3-4B-Base, Qwen3-8B-Base, and Qwen2.5-Math-7B.
With standard single-pass decoding, it improves on the base models by 10.69 to 11.75 percentage points and outperforms both verifier-supervised GRPO and OPPD without lookahead.
\end{abstract}

%% file: sections/01_introduction.tex
\section{Introduction}
\label{sec:introduction}

Reinforcement learning with verifiable rewards (RLVR) has substantially improved mathematical reasoning and code generation in large language models~\cite{chuSFTMemorizesRL2025}.
Examples include GRPO~\cite{shaoDeepSeekMathPushingLimits2024}, DAPO~\cite{yuDAPOOpenSourceLLM2025}, and DeepSeek-R1~\cite{deepseek-aiDeepSeekR1IncentivizingReasoning2025} (Figure~\ref{fig:comparison}(a)).
An outcome verifier requires reference answers and supplies a sparse reward only after the model completes a response~\cite{yueDoesReinforcementLearning2025}.
When all responses in a group succeed or all fail, their group-relative advantages vanish.
On-policy distillation (OPD) obtains denser feedback by asking a stronger teacher to score individual tokens along student trajectories~\cite{agarwalOnPolicyDistillationLanguage2024,guMiniLLMKnowledgeDistillation2025,luOnPolicyDistillation2025}.
In privileged on-policy self-distillation (OPSD, Figure~\ref{fig:comparison}(b)), the model itself serves as the teacher after conditioning on a reference solution~\cite{hubotterReinforcementLearningSelfDistillation2026,zhaoSelfDistilledReasonerOnPolicy2026a,shenfeldSelfDistillationEnablesContinual2026}.
Both approaches still depend on an external teacher or a privileged solution.

\input{resources/fig_comparison}

Recent studies attribute much of the reasoning gain from RL post-training to concentrating probability on reasoning paths already supported by the base model~\cite{yueDoesReinforcementLearning2025,huangSelfImprovementLanguageModels2024,heRewardingUnlikelyLifting2025}.
One way to express this sharpening is through the sequence-level power distribution $\pi_\alpha(y\mid x)\propto p_T(y\mid x)^\alpha$ of a frozen base model $p_T$, with $\alpha>1$.
Training-free samplers (Figure~\ref{fig:comparison}(c)) can match or exceed RL performance without a verifier. These include MCMC resampling~\cite{karanReasoningSamplingYour2025,jiangPreSTOPredictiveSubtree2026}, lookahead scaling~\cite{jiScalablePowerSampling2026}, and sequential Monte Carlo (SMC) methods~\cite{aziziPowerSMCLowLatencySequenceLevel2026,nguyenModelKnowsDecoder2026}.
Each new query incurs the cost of iterative search or multiple particles.
Lowering the decoding temperature to $\tau=1/\alpha$~\cite{wangContextualTemperatureLanguage2020} generally fails to reproduce $\pi_\alpha$ because the partition function over continuations varies with the prefix~\cite{karanReasoningSamplingYour2025,tomihariPowerDistributionBridges2026}.
Offline power self-distillation amortizes some of this cost through supervised fine-tuning~\cite{tomihariPowerDistributionBridges2026}. It still requires expensive offline sampling, and the fixed teacher trajectories cannot adapt as the student changes.

How much weight should a student-generated block receive before the response is complete?
Two blocks with equal probability under $p_T$ at the same prefix can have different conditional probabilities under $\pi_\alpha$.
What distinguishes them is the sum of powered probabilities over all valid suffixes after each block, the \emph{future mass} $\zeta_\alpha(h\mid x)$ of the resulting prefix $h$~\cite{jiScalablePowerSampling2026,potraghlooSharpenSearchOnPolicy2026}.
The local block likelihood alone cannot distinguish the continuation potential of these prefixes.

We propose \textbf{Sharpen-OPSD} (Figure~\ref{fig:comparison}(d)), an on-policy self-distillation framework that requires no reference solutions, verifiers, privileged context, or external teachers.
The student extends a set of particles one block at a time. The frozen base model scores each new block and estimates future mass at its endpoint by short lookahead rollouts.
For exploration, this estimate combines with accumulated weights to determine which prefixes receive copies in the next round. Residual weights correct for that selection.
For learning, the same estimate combines with the current block's likelihood ratio to form a teacher score. We use these scores for weighted maximum likelihood on the blocks the student actually generated along surviving lineages.

This design moves search into training. Inference-time power samplers repeat the search for every query~\cite{karanReasoningSamplingYour2025,aziziPowerSMCLowLatencySequenceLevel2026,nguyenModelKnowsDecoder2026}, and offline self-distillation trains on a fixed sample~\cite{tomihariPowerDistributionBridges2026}.
Sharpen-OPSD instead generates fresh particles as the student evolves and requires only standard autoregressive decoding at test time.
OPPD uses prefix weights without lookahead~\cite{potraghlooSharpenSearchOnPolicy2026}. Sharpen-OPSD uses future mass in both particle selection and blockwise credit assignment.

We evaluate three backbones from two model families (Qwen3-4B-Base, Qwen3-8B-Base, and Qwen2.5-Math-7B) on 183 problems from AIME 2024, AIME 2025, AMC 2023, AIME 2026, and SMT 2025.
With single-pass decoding, Sharpen-OPSD improves mean pass@1 across the five benchmarks by 10.69 to 11.75 percentage points over the base models and by 1.89 to 2.33 points over OPPD.
It also exceeds GRPO by 2.13 to 4.22 points without access to reference answers or verifiers.

Our contributions are threefold.
\begin{itemize}
    \item \textbf{On-policy power self-distillation without external supervision.}
    We derive a local teacher score from the blockwise decomposition of the forward KL divergence from $\pi_\alpha$ and train a single-pass policy on student-generated blocks.
    \item \textbf{Future-mass dual coupling.}
    A single estimate from short base-model rollouts guides auxiliary resampling and blockwise teacher weighting, affecting both prefix survival and each block's contribution to learning.
    \item \textbf{Evaluation across model families and competitions.}
    On all three backbones, Sharpen-OPSD improves mean single-pass performance over the base model, GRPO, and OPPD across the five benchmarks.
\end{itemize}

%% file: resources/fig_comparison.tex
\begin{figure}[t]
    \centering
    \includegraphics[width=\textwidth]{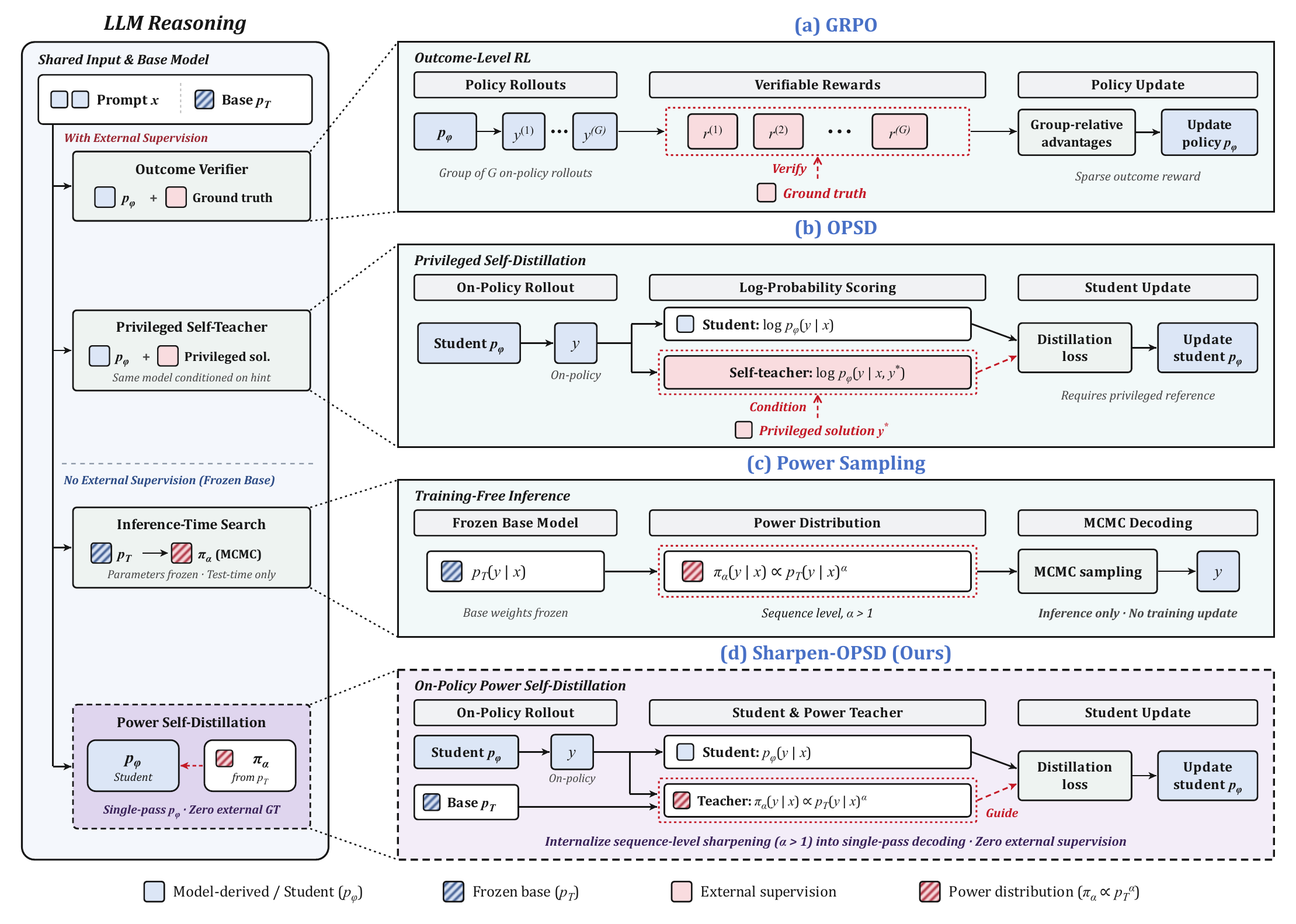}
    \caption{\textbf{Sharpen-OPSD internalizes sequence-level distribution sharpening into single-pass decoding without external supervision.} \textbf{(a) GRPO} relies on external ground truth and verifiable rewards across sampled rollouts $y^{(1)},\dots,y^{(G)}$ to compute group-relative advantages. \textbf{(b) OPSD} removes the external verifier but still conditions the self-teacher on an external privileged solution to score the student's on-policy rollout $y$. \textbf{(c) Power sampling} targets the sequence-level power distribution $\pi_\alpha\propto p_T^\alpha$ ($\alpha > 1$) via MCMC at inference time only, leaving the base model $p_T$ unchanged. \textbf{(d) Sharpen-OPSD (Ours)} eliminates external supervision altogether by distilling the frozen base model's sequence-level power distribution $\pi_\alpha\propto p_T^\alpha$ into the on-policy student $p_\phi$ for single-pass decoding.}
    \label{fig:comparison}
\end{figure}

%% file: sections/02_preliminaries.tex
\section{Preliminaries}
\label{sec:preliminaries}

We derive the block conditionals of the sequence-level power distribution and use the chain rule for forward KL divergence to identify the supervision needed at each block boundary.

Given a prompt $x\sim\mathcal D$, let $y=(y_1,\ldots,y_{|y|})$ be a response over a finite vocabulary $\mathcal V$ containing \texttt{EOS}.
The set $\mathcal Y(x)$ consists of all complete responses under the stopping rule.
Generation ends at \texttt{EOS} or the length limit $L_{\max}$. When a block-end stopping criterion is active, any prefix satisfying it at a block boundary is also terminal.
We follow the notation of OPPD~\cite{potraghlooSharpenSearchOnPolicy2026}. The frozen teacher $p_T$ is the initial base model in self-distillation, and $p_\phi$ is the trainable student. Both assign positive probability to every token at each unfinished prefix. For either model we have
\begin{equation}
p(y\mid x)=\prod_{t=1}^{|y|}p(y_t\mid x,y_{<t}),
\qquad p\in\{p_T,p_\phi\}.
\label{eq:sequence_prob}
\end{equation}

Partition $y=a_1\cdots a_J$ into blocks of length $B\ge 1$, allowing a shorter final block.
There are at most $J_{\max}=\lceil L_{\max}/B\rceil$ rounds.
Write $h_b=a_{<b}$, with $h_1=\emptyset$ and $h_{b+1}=h_ba_b$.
Let $\mathcal P_b^{\mathrm{live}}(x)$ be the set of unfinished prefixes at round $b$ and $\mathcal A(h_b;x)$ the set of legal next blocks.
For a block $a=(a'_1,\ldots,a'_\ell)$, any autoregressive policy $p$ assigns probability $p(a\mid x,h)=\prod_{j=1}^\ell p(a'_j\mid x,h a'_{<j})$.

\subsection{Sequence-Level Power Distribution and Future Mass}
\label{sec:prelim_power}

The sequence-level power distribution of the teacher is~\cite{karanReasoningSamplingYour2025,aziziPowerSMCLowLatencySequenceLevel2026,potraghlooSharpenSearchOnPolicy2026}
\begin{equation}
\pi_\alpha(y\mid x)
=\frac{p_T(y\mid x)^\alpha}{Z_\alpha(x)},
\qquad
Z_\alpha(x)
=\sum_{y'\in\mathcal{Y}(x)}p_T(y'\mid x)^\alpha.
\label{eq:power_target}
\end{equation}
We use $\alpha>1$ for sharpening. At $\alpha=1$, the same definition gives $\pi_1=p_T$, as in the unsharpened control.
For a legal prefix $h$, let $\mathcal U(h;x)$ contain all suffixes $u$ such that $hu\in\mathcal Y(x)$. We call the sum of their powered probabilities the \emph{future mass},
\begin{equation}
\zeta_\alpha(h\mid x)
:=\sum_{u\in\mathcal{U}(h;x)}
p_T(u\mid x,h)^\alpha.
\label{eq:future_mass}
\end{equation}
This definition connects the scaling factor of Scalable Power Sampling (SPS)~\cite{jiScalablePowerSampling2026} to the twist function of OPPD~\cite{potraghlooSharpenSearchOnPolicy2026}. For a fixed prompt and history $y_{<t}$, appending token $v$ gives
\[
\underbrace{\zeta_t(v)}_{\text{SPS}}
=\zeta_\alpha(y_{<t}v\mid x)
=\underbrace{V_t(y_{<t}v)}_{\text{OPPD}}.
\]
We use $\zeta_\alpha$ throughout so that the same notation covers a single token and a block of up to $B$ tokens.
At the root, $\zeta_\alpha(\emptyset\mid x)=Z_\alpha(x)$. At a terminal prefix, $\mathcal U(h;x)=\{\epsilon\}$ and $\zeta_\alpha(h\mid x)=1$.
The complete suffixes are the leaves of a finite tree, so $\sum_{u\in\mathcal U(h;x)}p_T(u\mid x,h)=1$.
Write $P_{T,h}^{\mathrm{suf}}$ for this suffix distribution and $\mathcal H_\alpha(P)=(1-\alpha)^{-1}\log\sum_u P(u)^\alpha$ for R\'enyi entropy.
Then $\log \zeta_\alpha(h\mid x)=(1-\alpha)\mathcal H_\alpha(P_{T,h}^{\mathrm{suf}})$.
A more concentrated suffix distribution therefore has greater future mass~\cite{jiScalablePowerSampling2026,nguyenModelKnowsDecoder2026}.

For any $h_b\in\mathcal P_b^{\mathrm{live}}(x)$, summing over all valid suffixes and factoring $p_T(h_bu\mid x)=p_T(h_b\mid x)p_T(u\mid x,h_b)$ gives the prefix marginal
\begin{equation}
\begin{aligned}
\pi_\alpha(h_b\mid x)
&=\sum_{u\in\mathcal U(h_b;x)}\frac{p_T(h_bu\mid x)^\alpha}{Z_\alpha(x)}\\
&=\frac{p_T(h_b\mid x)^\alpha}{Z_\alpha(x)}
  \sum_{u\in\mathcal U(h_b;x)} p_T(u\mid x,h_b)^\alpha
=\frac{p_T(h_b\mid x)^\alpha \zeta_\alpha(h_b\mid x)}{Z_\alpha(x)}.
\end{aligned}
\label{eq:prefix_marginal}
\end{equation}
Applying the same identity to $h_ba_b$ and dividing by the marginal of $h_b$ cancels $p_T(h_b\mid x)^\alpha/Z_\alpha(x)$.
The resulting block conditional and the recursion obtained by summing over next blocks are
\begin{equation}
\begin{aligned}
\pi_\alpha(a_b\mid x,h_b)
&=\frac{p_T(a_b\mid x,h_b)^\alpha \zeta_\alpha(h_ba_b\mid x)}{\zeta_\alpha(h_b\mid x)},\\
\zeta_\alpha(h_b\mid x)
&=\sum_{a_b\in\mathcal A(h_b;x)}
 p_T(a_b\mid x,h_b)^\alpha \zeta_\alpha(h_ba_b\mid x).
\end{aligned}
\label{eq:block_power_cond}
\end{equation}

The locally optimal one-token importance proposal~\cite{potraghlooSharpenSearchOnPolicy2026} samples the teacher at temperature $\tau=1/\alpha$. We denote it by $q^\star(v\mid x,h)=p_T(v\mid x,h)^\alpha/Z_T(x,h)$, where $Z_T(x,h)=\sum_{v'\in\mathcal V}p_T(v'\mid x,h)^\alpha$.
For a one-token block, Eq.~\eqref{eq:block_power_cond} also contains $\zeta_\alpha(hv\mid x)$, which can vary with $v$.
This dependence explains why local temperature scaling generally differs from sequence-level sharpening~\cite{karanReasoningSamplingYour2025,jiScalablePowerSampling2026}.
Section~\ref{sec:method_future} uses the tractable proposal $q^\star$ to estimate this suffix factor.

\subsection{Sequential Monte Carlo and Twisted SMC}
\label{sec:prelim_smc}

Following the power SMC sampler in OPPD~\cite{potraghlooSharpenSearchOnPolicy2026}, we maintain $N$ particles~\cite{chopinCentralLimitTheorem2004}. A superscript $(i)$ identifies a particle and a subscript $b$ identifies a block round. For a token $y_t$ drawn from proposal $q_t$ at prefix $y_{<t}$, the incremental importance weight is
\[
\omega_t=\frac{p_T(y_t\mid x,y_{<t})^\alpha}{q_t(y_t\mid x,y_{<t})}.
\]
Multiplying these increments over a block gives the block importance ratio. We write $q$ for the proposal evaluated at the given prefix and use the same notation for its product over a block.
At a new prefix $h'=ha$, twisted SMC can use the intermediate target $p_T(h'\mid x)^\alpha\psi(h'\mid x)$, where a positive function $\psi$ guides which prefixes to extend~\cite{zhaoProbabilisticInferenceLanguage2024}.
By Eq.~\eqref{eq:prefix_marginal}, choosing $\psi=\zeta_\alpha$ makes this target proportional to the exact prefix marginal $\pi_\alpha(h'\mid x)$. This observation motivates our choice of ancestor probabilities.

Let $W_b=(W_b^{(1)},\ldots,W_b^{(N)})$ be the normalized particle weights before lookahead. Their effective sample size is $\mathrm{ESS}(W_b)=\big(\sum_{i=1}^N (W_b^{(i)})^2\big)^{-1}$.
Section~\ref{sec:method_resampling} uses the ESS of the base weights to decide when to resample and a separate distribution incorporating lookahead to choose ancestors.

\subsection{On-Policy Distillation and Sequence-Level Forward KL}
\label{sec:prelim_opd}

In on-policy distillation, a frozen teacher $p_{\mathrm{tea}}$ with the same vocabulary supervises the student at each prefix the student visits~\cite{agarwalOnPolicyDistillationLanguage2024}.
We write $\mathrm{sg}$ for the stop-gradient operator applied to the sampling distribution. The objective is
\begin{equation}
\mathcal{L}_{\mathrm{OPD}}(\phi)
=
\mathbb{E}_{\substack{x\sim\mathcal{D}\\y\sim\mathrm{sg}(p_\phi(\cdot\mid x))}}
\left[
\frac{1}{|y|}
\sum_{t=1}^{|y|}
D\!\left(
p_{\mathrm{tea}}(\cdot\mid x,y_{<t})
\,\Vert\,
p_\phi(\cdot\mid x,y_{<t})
\right)
\right],
\label{eq:opd}
\end{equation}
where $D$ is a token-level divergence such as forward KL, reverse KL, or Jensen-Shannon divergence~\cite{agarwalOnPolicyDistillationLanguage2024}.
Reasoning models often use reverse KL to favor modes~\cite{guMiniLLMKnowledgeDistillation2025,luOnPolicyDistillation2025}.
Separating the choice of trajectory source from the direction of KL also allows stable weighted cross-entropy updates with on-policy prefixes and forward KL~\cite{zhaoDecouplingKLTrajectories2026}.

OPPD uses the R\'enyi divergence $D_\beta(\pi_\alpha\Vert p_\phi)$~\cite{potraghlooSharpenSearchOnPolicy2026}. We take its forward-KL limit at $\beta=1$ and omit the token-level anchor ($\lambda=0$). The ideal sequence-level objective is
\begin{equation}
\min_\phi \;
\mathbb{E}_{x\sim\mathcal{D}}
\left[
D_{\mathrm{KL}}\!\left(\pi_\alpha(\cdot\mid x)\,\Vert\,p_\phi(\cdot\mid x)\right)
\right]
\;\Longleftrightarrow\;
\max_\phi \;
\mathbb{E}_{x\sim\mathcal{D},\,y\sim \pi_\alpha(\cdot\mid x)}
\left[
\log p_\phi(y\mid x)
\right].
\label{eq:sequence_kl}
\end{equation}
For a fixed prompt, the block factorization of the autoregressive probability and the chain rule for KL give exact decompositions of the divergence and its gradient over unfinished boundaries,
\begin{equation}
D_{\mathrm{KL}}\!\left(\pi_\alpha(\cdot\mid x)\,\Vert\,p_\phi(\cdot\mid x)\right)
=\sum_{b=1}^{J_{\max}}\sum_{h_b\in\mathcal{P}_b^{\mathrm{live}}(x)}
\pi_\alpha(h_b\mid x)\,
D_{\mathrm{KL}}\!\left(\pi_\alpha(\cdot\mid x,h_b)\,\Vert\,p_\phi(\cdot\mid x,h_b)\right),
\label{eq:kl_blocks}
\end{equation}
\begin{equation}
\nabla_\phi D_{\mathrm{KL}}\!\left(\pi_\alpha(\cdot\mid x)\,\Vert\,p_\phi(\cdot\mid x)\right)
=-\sum_{b=1}^{J_{\max}}\sum_{h_b\in\mathcal{P}_b^{\mathrm{live}}(x)}
\pi_\alpha(h_b\mid x)\,
\mathbb{E}_{a_b\sim \pi_\alpha(\cdot\mid x,h_b)}
\!\left[\nabla_\phi \log p_\phi(a_b\mid x,h_b)\right].
\label{eq:kl_gradient}
\end{equation}

The prefix marginal $\pi_\alpha(h_b\mid x)$ weights the probability of reaching a boundary, while the block conditional $\pi_\alpha(a_b\mid x,h_b)$ determines which actions to learn there.
The same future mass at $h_ba_b$ enters the next prefix marginal and the current block conditional.
Sharpen-OPSD uses this factor to select prefixes for exploration and to score candidate blocks for distillation.

%% file: sections/03_method.tex
\section{Methodology}
\label{sec:method}

Given $x\sim\mathcal D$ and a frozen base model $p_T$, we train $p_\phi$ to approximate $\pi_\alpha(y\mid x)\propto p_T(y\mid x)^\alpha$ for $\alpha>1$ without reference solutions, automated verifiers, or external teachers.
Before each update we take a student snapshot $\phi_{\mathrm r}=\mathrm{sg}(\phi)$. The snapshot generates the data and the current student $p_\phi$ receives the gradient. Following OPPD~\cite{potraghlooSharpenSearchOnPolicy2026}, we use the snapshot at temperature $1/\alpha$ to propose tokens:
\begin{equation}
q(v\mid x,h)=\frac{p_{\phi_{\mathrm r}}(v\mid x,h)^\alpha}
{\sum_{v'\in\mathcal V}p_{\phi_{\mathrm r}}(v'\mid x,h)^\alpha}.
\label{eq:student_proposal}
\end{equation}
We advance $N$ particles in blocks of up to $B$ tokens. The proposal $q$ generates the blocks used for training. The frozen teacher proposal $q^\star$ generates only short continuations for estimating future mass.

Figure~\ref{fig:method} and Algorithm~\ref{alg:sharpen_opsd} in Appendix~\ref{app:sharpen_algorithm} summarize the procedure.
After each expansion, the frozen base model scores the new blocks and estimates future mass at their endpoints using short lookahead rollouts.
We call the two uses of this estimate \emph{future-mass dual coupling}.
It guides auxiliary resampling to allocate further exploration and weights blockwise forward-KL distillation to assign credit during learning.

\input{resources/fig_method}

\subsection{Short-Horizon Lookahead Estimation of Future Mass}
\label{sec:method_future}

As shown in Section~\ref{sec:prelim_power}, evaluating the suffix partition function $\zeta_\alpha(h \mid x)$ exactly requires summing over the exponentially large set of suffixes $\mathcal{U}(h; x)$.
For a fixed prompt $x$, suppress $x$ in the conditioning arguments and let $\mathcal U_s(h)$ be the set of suffixes obtained by stopping at termination or after $s$ tokens, whichever comes first.
Define the $s$-step future mass by
\begin{equation}
\zeta_\alpha^{(s)}(h)=\sum_{z\in\mathcal U_s(h)}p_T(z\mid h)^\alpha,\qquad \zeta_\alpha^{(0)}(h)=1.
\label{eq:finite_mass}
\end{equation}
For a terminal prefix the only suffix is the empty string, so its future mass is one at every horizon.
We assume that $p_T$ assigns positive probability to every token in the finite vocabulary at each unfinished prefix.

Write $h_b^{\prime(i)}=h_b^{(i)}a_b^{(i)}$ for the prefix of particle $i$ after block $b$.
At a terminal prefix $h=h_b^{\prime(i)}$, set $\widehat{\zeta}_b^{(i)}=1$.
For an unfinished prefix, SPS estimates the scaling factor with continuations from $p_T$~\cite[Eq.~(3)]{jiScalablePowerSampling2026}. We use a fixed rollout count $R$ and horizon $H$ (the $M_t$ and $H_t$ of SPS). For any proposal $g$ with full support on $\mathcal U_H(h)$,
\[
\zeta_\alpha^{(H)}(h)
=\mathbb E_{z\sim p_T(\cdot\mid h)}[p_T(z\mid h)^{\alpha-1}]
=\mathbb E_{z\sim g(\cdot\mid h)}
  \left[\frac{p_T(z\mid h)^\alpha}{g(z\mid h)}\right].
\]
Both expectations use the stopping rule of $\mathcal U_H(h)$. We draw $R\ge 1$ independent continuations $z^{(1)},\ldots,z^{(R)}$ of at most $H$ tokens from $g=q^\star$, stopping early at \texttt{EOS}.
When $H<B$ and $B$ divides $L_{\max}$, the next block boundary and the length limit both lie beyond the lookahead window. Only \texttt{EOS} can stop a rollout early, so the proposal and $\mathcal U_H(h)$ have the same stopping rule.
Writing $q^\star(z\mid h)=\prod_{j=1}^{|z|}q^\star(z_j\mid hz_{<j})$ cancels the powered token probabilities in the importance ratio. We take an empty product to be one.
With $Z_T(h)=\sum_{v\in\mathcal V}p_T(v\mid h)^\alpha$, the estimator at $h=h_b^{\prime(i)}$ is
\begin{equation}
\widehat{\zeta}_b^{(i)}=\widehat{\zeta}_\alpha^{(H)}(h)
=\frac{1}{R}\sum_{r=1}^{R}\frac{p_T(z^{(r)}\mid h)^\alpha}{q^\star(z^{(r)}\mid h)}
=\frac{1}{R}\sum_{r=1}^{R}\prod_{j=1}^{|z^{(r)}|}Z_T\!\left(hz^{(r)}_{<j}\right).
\label{eq:future_mass_est}
\end{equation}
Under these stopping conditions, $\mathbb E[\widehat{\zeta}_\alpha^{(H)}(h)\mid h]=\zeta_\alpha^{(H)}(h)$. We suppress $\alpha$ and $H$ in the particle notation $\widehat{\zeta}_b^{(i)}$.
At a fixed prefix $s$, the incremental importance weight
$p_T(v\mid s)^\alpha/q^\star(v\mid s)$ equals $Z_T(s)$ for every token $v$ drawn from $q^\star$~\cite{aziziPowerSMCLowLatencySequenceLevel2026}.
The weight of a full continuation can still vary because the prefixes it visits depend on the tokens drawn.
We discard the lookahead tokens after computing $\widehat{\zeta}_b^{(i)}$. They never enter the student log-likelihood.

Fix an unfinished block-boundary prefix $h$ and write $P_h(a)=\pi_\alpha(a\mid x,h)$.
Let $\mathcal A(h;x)$ denote the set of legal next blocks.
Replacing the full future mass $\zeta_\alpha(ha)$ with its $H$-step counterpart and renormalizing gives
\begin{equation}
P_h^{(H)}(a)=
\frac{p_T(a\mid h)^\alpha \zeta_\alpha^{(H)}(ha)}
     {\zeta_\alpha^{(B+H)}(h)},
\qquad a\in\mathcal A(h;x).
\label{eq:finite_block}
\end{equation}

\begin{theorem}[Truncation error of the block conditional]
\label{thm:finite_horizon}
Let $\alpha>1$ and let the block length $B\ge 1$ and lookahead horizon $H\ge 0$ be integers.
Then $\zeta_\alpha^{(H)}(h)$ is nonincreasing in $H$, with $1\ge \zeta_\alpha^{(H)}(h)\ge \zeta_\alpha(h)>0$, and
\begin{equation}
0\le D_{\mathrm{KL}}\!\left(P_h\Vert P_h^{(H)}\right)
\le \log\frac{\zeta_\alpha^{(B+H)}(h)}{\zeta_\alpha(h)}.
\label{eq:finite_kl}
\end{equation}
The upper bound is nonincreasing in $H$ and vanishes when $B+H\ge L_{\max}-|h|$.
In particular, the no-lookahead distribution $P_h^{(0)}(a)\propto p_T(a\mid h)^\alpha$ equals $P_h$ if and only if $\zeta_\alpha(ha)$ is constant across all legal blocks $a$.
\end{theorem}

The proof is in Appendix~\ref{app:finite_horizon}.
At fixed $H$, increasing the number of samples $R$ can reduce the variance of $\widehat{\zeta}_b^{(i)}$ but leaves the truncation bound unchanged.
To see how future mass affects the choice between two blocks $a$ and $a'$ at the same prefix, consider their odds under the exact target,
\begin{equation}
\frac{P_h(a)}{P_h(a')}
=\left(\frac{p_T(a\mid h)}{p_T(a'\mid h)}\right)^\alpha
\frac{\zeta_\alpha(ha)}{\zeta_\alpha(ha')}.
\label{eq:future_odds}
\end{equation}
When the base model assigns equal probability to the two blocks, $P_h^{(0)}$ gives them equal weight, whereas $P_h$ weights them in proportion to their future mass.

\subsection{Exploration via Future-Mass-Guided Auxiliary Resampling}
\label{sec:method_resampling}

Resampling by accumulated prefix likelihood alone can fill particle slots with locally likely paths that are hard to continue.
A promising path through an uncertain reasoning step can then disappear before its longer-term advantage becomes apparent.
We incorporate $\widehat{\zeta}_b^{(i)}$ into ancestor selection and correct for this choice using unnormalized residual weights.

At round $b$, each unfinished particle $i$ draws $a_b^{(i)}\sim q(\cdot\mid x,h_b^{(i)})$ and appends it to its prefix.
A finished particle takes the empty action $\epsilon$ and retains its prefix.
The log importance increment for the block is the sum of $\log\omega_t$ over its tokens,
\begin{equation}
d_b^{(i)}=\alpha\log p_T(a_b^{(i)}\mid x,h_b^{(i)})-\log q(a_b^{(i)}\mid x,h_b^{(i)}).
\label{eq:block_increment}
\end{equation}
The empty action has $d_b^{(i)}=0$.

For $\alpha>1$, increments at active token positions are typically negative. For example, when $p_{\phi_{\mathrm r}}=p_T$, each increment equals $\log Z_T\le 0$.
Assigning zero to all positions after termination then favors short responses.
Following OPPD~\cite{potraghlooSharpenSearchOnPolicy2026}, we impute the mean log increment of active particles at each position after termination (\emph{mean-live debiasing}).
Let $B_b=\min\{B,L_{\max}-(b-1)B\}$. Let $m_{b,j}^{(i)}$ indicate whether particle $i$ generated a token at position $j$ of block $b$, counting \texttt{EOS}. At active positions set $\delta_{b,j}^{(i)}=\log\omega_{(b-1)B+j}^{(i)}$, and set it to zero elsewhere. The mean increment and corrected block score are
\begin{equation}
\bar\delta_{b,j}=
\frac{\sum_{i=1}^{N}\delta_{b,j}^{(i)}}{\max\!\left\{1,\sum_{i=1}^{N}m_{b,j}^{(i)}\right\}},\qquad
\widetilde d_b^{(i)}=
\sum_{j=1}^{B_b}\left[\delta_{b,j}^{(i)}+(1-m_{b,j}^{(i)})\bar\delta_{b,j}\right].
\label{eq:mean_live}
\end{equation}
Initialize $W_0^{+,(i)}=1/N$. Let $\widetilde W_b^{(i)}$ denote the cumulative weight before normalization and $W_b^{(i)}$ the normalized weight. We select ancestors with probability $\rho_b^{(i)}$:
\begin{equation}
\widetilde W_b^{(i)}=W_{b-1}^{+,(i)}\exp(\widetilde d_b^{(i)}),\qquad
W_b^{(i)}=\frac{\widetilde W_b^{(i)}}{\sum_{m=1}^N\widetilde W_b^{(m)}},\qquad
\rho_b^{(i)}=\frac{W_b^{(i)}\widehat{\zeta}_b^{(i)}}{\sum_{m=1}^N W_b^{(m)}\widehat{\zeta}_b^{(m)}}.
\label{eq:base_and_selection_weights}
\end{equation}
Whenever unfinished particles remain and $\mathrm{ESS}(W_b)<\kappa N$ with $0<\kappa\le 1$, we use systematic resampling with probabilities $\rho_b$. Let $I_\ell$ be the parent index of offspring $\ell$ in the current round. We propagate the normalized residual weights
\begin{equation}
U_\ell=\frac{W_b^{(I_\ell)}}{N\rho_b^{(I_\ell)}},\qquad
W_b^{+,(\ell)}=\frac{U_\ell}{\sum_{m=1}^N U_m}
= \frac{1 / \widehat{\zeta}_b^{(I_\ell)}}{\sum_{m=1}^{N} 1 / \widehat{\zeta}_b^{(I_m)}}.
\label{eq:residual_weights}
\end{equation}
Otherwise, set $I_\ell=\ell$ and $W_b^{+,(\ell)}=W_b^{(\ell)}$. In either case $h_{b+1}^{(\ell)}=h_b^{\prime(I_\ell)}$.

\begin{theorem}[One-step residual correction for lookahead resampling]
\label{thm:residual}
Consider a round $b$ in which resampling occurs.
Let $\mathcal G_b$ be the $\sigma$-field generated by the block-end prefixes, base weights, and strictly positive future mass estimates before resampling.
Write $C_i=\sum_{\ell=1}^N\mathbf 1\{I_\ell=i\}$ for the number of copies of particle $i$.
If $\mathbb E[C_i\mid\mathcal G_b]=N\rho_b^{(i)}$ for every $i$, then for any bounded function $f$ the unnormalized residual weights $U_\ell$ satisfy
\begin{equation}
\mathbb E\!\left[
\sum_{\ell=1}^N U_\ell f(h_b^{\prime(I_\ell)})\,\middle|\,\mathcal G_b
\right]
=\sum_{i=1}^N W_b^{(i)}f(h_b^{\prime(i)}).
\label{eq:residual_identity}
\end{equation}
\end{theorem}

Systematic resampling satisfies this condition, as shown in Appendix~\ref{app:residual}.
For equal base weights, a larger $\widehat{\zeta}_b^{(i)}$ gives more copies in expectation and a smaller residual weight per copy.
Before normalization these effects cancel in conditional expectation, preserving the measure defined by $W_b$ even with approximate future mass.
After resampling, multiplying $W_b^{+,(\ell)}$ by the next lookahead factor yields a term proportional to $\widehat{\zeta}_{b+1}^{(\ell)}/\widehat{\zeta}_b^{(I_\ell)}$, the ratio of successive twisting functions in twisted SMC~\cite{zhaoProbabilisticInferenceLanguage2024}.

\subsection{Learning via Future-Mass-Weighted Blockwise Distillation}
\label{sec:method_loss}

A single terminal importance weight gives every block along a trajectory the same scalar weight. This offers little guidance on how to assign credit at intermediate reasoning steps.
We use the chain rule in Section~\ref{sec:prelim_opd} and the finite-horizon conditional $P_h^{(H)}$ in Theorem~\ref{thm:finite_horizon} to derive a teacher score for each block.

Fix an unfinished parent prefix $h$ and suppress $x$.
Draw $a\sim q(\cdot\mid h)$ from the frozen proposal and sample $R$ lookahead continuations $z^{(1:R)}$ from $ha$.
Write $d(a,h)=\alpha\log p_T(a\mid h)-\log q(a\mid h)$ for the unadjusted log increment.
Taking the conditional expectation over continuations gives $\mathbb E[\widehat{\zeta}_\alpha^{(H)}(ha)\mid ha]=\zeta_\alpha^{(H)}(ha)$ under the stopping conditions of Section~\ref{sec:method_future}.
When we sum over $a$, its proposal probability cancels the denominator of the importance ratio. The conditional forward-KL gradient is therefore
\begin{equation}
\nabla_\phi D_{\mathrm{KL}}\!\left(P_h^{(H)}\,\Vert\,p_\phi(\cdot\mid h)\right)
=-\frac{\mathbb{E}_{a,z^{(1:R)}\mid h}\!\left[
    e^{d(a,h)}\widehat{\zeta}_\alpha^{(H)}(ha)\nabla_\phi\log p_\phi(a\mid h)
  \right]}{\zeta_\alpha^{(B+H)}(h)},
\label{eq:conditional_gradient}
\end{equation}
where only the trainable policy $p_\phi$ receives gradients.

In a particle rollout, the parents $h_b^{(i)}$ generally have different unknown normalizers $\zeta_\alpha^{(B+H)}(h_b^{(i)})$.
We use the numerator of Eq.~\eqref{eq:conditional_gradient} to construct a practical surrogate. We replace the raw log increment by its length-adjusted counterpart and normalize across particles in the same round.
Following OPPD's distinction between sampling weights $W$ and training weights $\bar A$~\cite{potraghlooSharpenSearchOnPolicy2026}, we define
\begin{equation}
\widetilde A_b^{(i)}=\exp(\widetilde d_b^{(i)})\widehat{\zeta}_b^{(i)},\qquad
\bar A_b^{(i)}=\frac{\widetilde A_b^{(i)}}{\sum_{m=1}^{N}\widetilde A_b^{(m)}}.
\label{eq:block_teacher_weights}
\end{equation}
Both paths use the same future mass. The selection probability $\rho_b^{(i)}\propto W_{b-1}^{+,(i)}\widetilde A_b^{(i)}$ also depends on the incoming particle weight, whereas the teacher weight $\bar A_b^{(i)}\propto\widetilde A_b^{(i)}$ starts afresh at each block.

Once all particles for $x$ terminate after $J_x$ rounds, let $K_b(\ell)$ denote the round-$b$ ancestor of final trajectory $y^{(\ell)}$.
We renormalize the teacher weights over the final slots, counting each surviving copy:
\begin{equation}
A_{b,\mathrm{surv}}^{(\ell)}=\frac{\bar A_b^{(K_b(\ell))}}{\sum_{m=1}^{N}\bar A_b^{(K_b(m))}}.
\label{eq:surviving_block_weights}
\end{equation}
Let $S_b^{(i)}=\sum_{\ell=1}^N\mathbf 1\{K_b(\ell)=i\}$ count the surviving descendants of particle $i$ at round $b$.
Combining slots that share an ancestor gives the total supervision coefficient of that block,
\begin{equation}
c_b^{(i)}=\sum_{\ell:K_b(\ell)=i} A_{b,\mathrm{surv}}^{(\ell)}
=\frac{S_b^{(i)}\bar A_b^{(i)}}{\sum_{m=1}^{N}S_b^{(m)}\bar A_b^{(m)}}.
\label{eq:block_credit}
\end{equation}
For a fixed teacher score, more surviving descendants give a block greater weight. If no resampling occurs from round $b$ onward, $S_b^{(i)}=1$ and $c_b^{(i)}=\bar A_b^{(i)}$ for every $i$.

Let $\mathcal L_b(x)=\{i:|a_b^{(i)}|>0\}$ index nonempty blocks and $\bar L_x=N^{-1}\sum_{\ell=1}^N|y^{(\ell)}|$ denote the mean response length. For each prompt we minimize
\begin{equation}
\mathcal{L}_{\mathrm{OPSD}}(\phi;x)
=-\frac{1}{\bar L_x}
  \sum_{b=1}^{J_x}\sum_{i\in\mathcal{L}_b(x)}
  \mathrm{sg}(c_b^{(i)})\log p_\phi(a_b^{(i)}\mid x,h_b^{(i)}).
\label{eq:sharpen_loss}
\end{equation}
All $N$ final slots contribute to the normalization of $c_b^{(i)}$. Only nonempty student-generated blocks enter the log-likelihood.
The sampled trajectories, ancestry and teacher weights are held fixed. Gradients update only $p_\phi$ at temperature one.
At test time, the student generates a response in a single autoregressive pass without the frozen base model, particle search, or lookahead.

%% file: resources/fig_method.tex
\begin{figure}[t]
    \centering
    \includegraphics[width=\textwidth]{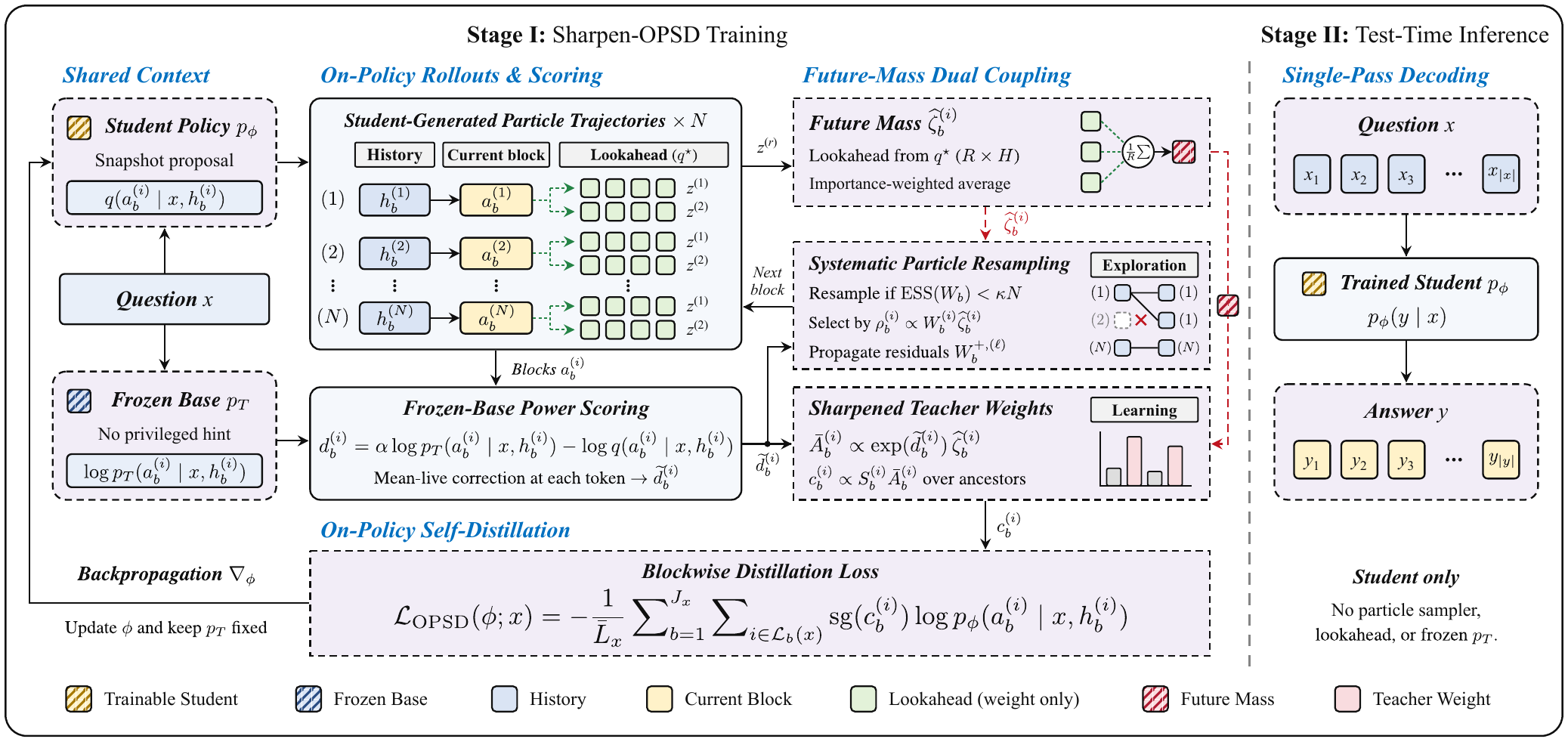}
    \caption{\textbf{Overview of Sharpen-OPSD.} The student $p_\phi$ and frozen teacher $p_T$ receive the same prompt $x$. A tempered student snapshot $q$ proposes blocks for $N$ particles. The teacher scores each block and generates $R$ short continuations from $q^\star$ to estimate the future mass $\widehat{\zeta}_b^{(i)}$. This estimate guides both ancestor selection, $\rho_b^{(i)}\propto W_b^{(i)}\widehat{\zeta}_b^{(i)}$, and teacher weighting, $\bar A_b^{(i)}\propto\exp(\widetilde d_b^{(i)})\widehat{\zeta}_b^{(i)}$. Surviving descendants determine the final coefficients $c_b^{(i)}$ in Eq.~\eqref{eq:sharpen_loss}. Only the student receives gradients and only the student runs at test time.}
    \label{fig:method}
\end{figure}

%% file: sections/04_experiments.tex
\section{Experiments}
\label{sec:experiments}

We evaluate Sharpen-OPSD across three base models and five mathematical competition benchmarks to answer two questions: (1) whether distilling a frozen base model's sharpened sequence distribution without reference answers or verifiers unlocks base reasoning and outperforms verifier-supervised RLVR in a single forward pass, and (2) how much consistent improvement future-mass dual coupling provides over lookahead-free on-policy power distillation.

\subsection{Experimental Setup}
\label{sec:exp_setup}

\paragraph{Base Models and Baselines.}
We evaluate three base models spanning two model families and parameter scales: Qwen3-4B-Base, Qwen3-8B-Base, and Qwen2.5-Math-7B.
On each backbone, we compare Sharpen-OPSD against the untrained base model (Base), GRPO~\cite{shaoDeepSeekMathPushingLimits2024} trained with binary correctness rewards from reference answers, and the verifier-free, lookahead-free baseline OPPD~\cite{potraghlooSharpenSearchOnPolicy2026}.
Both Sharpen-OPSD and OPPD train solely on problem prompts without reference solutions, automated verifiers, or external teachers.

\paragraph{Training Data and Default Protocol.}
The training pool comprises 4,000 mathematical problems sampled from OpenR1-Math-220k.
We use $N = 16$ particles per problem to match the particle count in OPPD~\cite{potraghlooSharpenSearchOnPolicy2026}.
We set the block size to $B = 64$ and use systematic resampling with an ESS threshold of $\kappa = 0.5$.
Following the default lookahead budget of rollout-based APPS~\cite{nguyenModelKnowsDecoder2026}, we estimate future mass at each active block boundary by sampling $R = 2$ continuations of up to $H = 16$ tokens each from the frozen base model.
The sharpening exponent $\alpha$ is linearly annealed from $1$ to $4$ over the first 20\% of training steps and held fixed thereafter.
All subsequent ablations and mechanistic diagnostics are conducted on Qwen3-4B-Base; full training hyperparameters and stopping criteria are detailed in Appendix~\ref{app:implementation}.

\paragraph{Evaluation Benchmarks and Metrics.}
Evaluation spans 183 problems across five mathematical competition benchmarks: AIME 2024, AIME 2025, AMC 2023, AIME 2026, and SMT 2025.
All methods on the same base model share an identical plain-text prompt and run standard single-pass autoregressive decoding at test time without search or lookahead.
We sample 4 independent responses per problem to compute pass@1 ($\uparrow$) and report the five-benchmark macro-average (Avg.); detailed decoding parameters, length limits, and scoring protocols are given in Appendix~\ref{app:implementation}.

\subsection{Main Results}
\label{sec:exp_main}

For each trained method and backbone, Table~\ref{tab:main_results} reports the highest pass@1 observed on each benchmark across the evaluated checkpoints.
We average these five benchmark-specific peaks with equal weight. The resulting average need not correspond to any single checkpoint.
Sharpen-OPSD achieves the highest average on all three backbones.

\input{resources/tab_main_results}

First, unsupervised on-policy self-distillation reliably unlocks latent base-model reasoning across backbones.
Sharpen-OPSD outperforms the untrained base model on all 15 model-benchmark pairs, lifting five-benchmark average pass@1 on Qwen3-4B-Base, Qwen3-8B-Base, and Qwen2.5-Math-7B from 10.16\%, 14.48\%, and 10.98\% to 21.91\%, 25.17\%, and 22.05\%, corresponding to net gains of 11.75, 10.69, and 11.07 percentage points.
Even though Qwen3-8B-Base starts from a stronger baseline, Sharpen-OPSD improves all five benchmarks by 6.13 to 18.13 percentage points, achieving double-digit gains on both AIME 2024 and AIME 2025 and reaching the highest overall average of 25.17\%.
These results show that on-policy self-distillation from the frozen base model's sequence-level power distribution converts high-probability reasoning trajectories latent in the base model into single-pass decoding accuracy.

Second, Sharpen-OPSD consistently outperforms GRPO despite GRPO's access to reference-answer rewards.
Although GRPO additionally uses ground-truth answers to compute verifiable terminal rewards during training, Sharpen-OPSD leads in five-benchmark average on every base model, surpassing GRPO by 4.22, 3.15, and 2.13 percentage points on Qwen3-4B-Base, Qwen3-8B-Base, and Qwen2.5-Math-7B, respectively.
At the individual benchmark level, Sharpen-OPSD exceeds GRPO on all five benchmarks for both Qwen3-4B-Base and Qwen3-8B-Base, and on four of five benchmarks for Qwen2.5-Math-7B, trailing slightly only on AIME 2026 at 10.00\% versus 10.83\%.
By contrast, GRPO drops 0.83 percentage points below Base on AIME 2024 for Qwen3-4B-Base.
This gap reflects a fundamental difference in supervision granularity: GRPO depends on sparse response-level binary rewards whose advantage signal vanishes when all sampled rollouts fail on hard problems, whereas Sharpen-OPSD injects lookahead weights reflecting continuation quality at every block boundary to deliver continuous, fine-grained credit assignment across long derivations.

Third, explicitly coupling future mass consistently outperforms lookahead-free OPPD.
Under the same reference-free and verifier-free setting, Sharpen-OPSD surpasses OPPD in five-benchmark average on all three base models by 2.33, 2.06, and 1.89 percentage points, respectively.
On Qwen3-4B-Base and Qwen3-8B-Base, Sharpen-OPSD matches or exceeds OPPD on every benchmark, with particularly pronounced gains on AIME 2025, AMC 2023, and AIME 2026 reaching up to 5.00 percentage points on a single benchmark.
On Qwen2.5-Math-7B, Sharpen-OPSD similarly outperforms OPPD by 4.16, 3.74, and 2.50 percentage points on AIME 2025, AMC 2023, and AIME 2026, trailing slightly only on SMT 2025 at 14.62\% versus 15.57\%.
These consistent cross-backbone improvements confirm that coupling future mass into both auxiliary resampling and blockwise distillation effectively mitigates the myopia of weighting solely by past prefixes.

\input{sections/04_3_opsd_degradation}
\input{sections/04_4_cross_scale}
\input{sections/04_5_ablations}

%% file: resources/tab_main_results.tex
\begin{table}[t]
    \centering
    \caption{Pass@1 (\% $\uparrow$) across five mathematics benchmarks. For each trained method and backbone, we select the checkpoint with the highest pass@1 separately on each benchmark. Avg.\ is the arithmetic mean of these five scores, which may come from different checkpoints. For this comparison, we use the original OPPD configuration~\cite{potraghlooSharpenSearchOnPolicy2026}. Colored subscripts show changes from the untrained base model. \textbf{Bold} and \underline{underline} mark the two highest distinct scores in each column within each backbone.}
    \label{tab:main_results}
    \small
    \definecolor{OursRow}{HTML}{EAF2FB}
    \definecolor{AvgCell}{HTML}{E4FFE4}
    \definecolor{GainGreen}{HTML}{1B7F3A}
    \definecolor{DropRed}{HTML}{C62828}
    \newcommand{\gain}[1]{\kern0.5pt\textsubscript{\textcolor{GainGreen}{\tiny${+}$#1}}}
    \newcommand{\drop}[1]{\kern0.5pt\textsubscript{\textcolor{DropRed}{\tiny${-}$#1}}}
    \setlength{\tabcolsep}{3pt}
    \renewcommand{\arraystretch}{1.18}
    \begin{tabularx}{\linewidth}{l*{6}{>{\centering\arraybackslash}X}}
        \toprule
        \textbf{Method} & \textbf{AIME24} & \textbf{AIME25} & \textbf{AMC23} & \textbf{AIME26} & \textbf{SMT25} & \textbf{Avg.} \\
        \midrule
        \multicolumn{7}{c}{\textbf{\textit{Student Model: Qwen3-4B-Base}}} \\
        \midrule
        Base & 10.83 & 3.33 & 23.75 & 5.83 & 7.08 & \cellcolor{AvgCell}10.16 \\
        GRPO & 10.00\drop{0.83} & 6.67\gain{3.34} & \underline{52.50}\gain{28.75} & \underline{7.50}\gain{1.67} & \underline{11.79}\gain{4.71} & \cellcolor{AvgCell}17.69\gain{7.53} \\
        OPPD & \underline{14.17}\gain{3.34} & \underline{9.17}\gain{5.84} & 51.25\gain{27.50} & \textbf{9.17}\gain{3.34} & \textbf{14.15}\gain{7.07} & \cellcolor{AvgCell}\underline{19.58}\gain{9.42} \\
        \rowcolor{OursRow}
        \textbf{Sharpen-OPSD (Ours)} & \textbf{15.83}\gain{5.00} & \textbf{14.17}\gain{10.84} & \textbf{56.25}\gain{32.50} & \textbf{9.17}\gain{3.34} & \textbf{14.15}\gain{7.07} & \cellcolor{AvgCell}\textbf{21.91}\gain{11.75} \\
        \midrule
        \multicolumn{7}{c}{\textbf{\textit{Student Model: Qwen3-8B-Base}}} \\
        \midrule
        Base & 8.33 & 4.17 & 43.12 & 5.00 & 11.79 & \cellcolor{AvgCell}14.48 \\
        GRPO & 15.00\gain{6.67} & \underline{12.50}\gain{8.33} & 55.62\gain{12.50} & \underline{10.00}\gain{5.00} & \underline{16.98}\gain{5.19} & \cellcolor{AvgCell}22.02\gain{7.54} \\
        OPPD & \underline{17.50}\gain{9.17} & \textbf{15.83}\gain{11.66} & \underline{57.50}\gain{14.38} & 9.17\gain{4.17} & 15.57\gain{3.78} & \cellcolor{AvgCell}\underline{23.11}\gain{8.63} \\
        \rowcolor{OursRow}
        \textbf{Sharpen-OPSD (Ours)} & \textbf{18.33}\gain{10.00} & \textbf{15.83}\gain{11.66} & \textbf{61.25}\gain{18.13} & \textbf{12.50}\gain{7.50} & \textbf{17.92}\gain{6.13} & \cellcolor{AvgCell}\textbf{25.17}\gain{10.69} \\
        \midrule
        \multicolumn{7}{c}{\textbf{\textit{Student Model: Qwen2.5-Math-7B}}} \\
        \midrule
        Base & 10.00 & 7.50 & 28.75 & 2.50 & 6.13 & \cellcolor{AvgCell}10.98 \\
        GRPO & \underline{13.33}\gain{3.33} & 8.33\gain{0.83} & \underline{56.25}\gain{27.50} & \textbf{10.83}\gain{8.33} & 10.85\gain{4.72} & \cellcolor{AvgCell}19.92\gain{8.94} \\
        OPPD & \textbf{14.17}\gain{4.17} & \underline{9.17}\gain{1.67} & 54.38\gain{25.63} & 7.50\gain{5.00} & \textbf{15.57}\gain{9.44} & \cellcolor{AvgCell}\underline{20.16}\gain{9.18} \\
        \rowcolor{OursRow}
        \textbf{Sharpen-OPSD (Ours)} & \textbf{14.17}\gain{4.17} & \textbf{13.33}\gain{5.83} & \textbf{58.12}\gain{29.37} & \underline{10.00}\gain{7.50} & \underline{14.62}\gain{8.49} & \cellcolor{AvgCell}\textbf{22.05}\gain{11.07} \\
        \bottomrule
    \end{tabularx}
\end{table}

%% file: sections/04_3_opsd_degradation.tex
\subsection{Analyzing Performance Degradation in OPSD}
\label{sec:opsd_degradation}

We initialize both the teacher and the student from Qwen3-4B-Base.
The teacher remains frozen and has access to the reference solution and the final answer.
We update all student parameters by minimizing the forward KL divergence from the teacher to the student over the full vocabulary, conditioned on prefixes generated by the student.

As Figure~\ref{fig:opsd_vs_base} shows, by step~50, Avg.\ (pass@1) has fallen from the base model's 10.16\% to 2.39\%, and Avg.\ (pass@4) from 25.03\% to 7.54\%.
By step~300, none of the 732 responses are correct.

\input{resources/fig_opsd_vs_base}

\paragraph{OPSD weakens the base model's preference for high-probability tokens.}
To understand this decline, we examine how OPSD changes the base model's predictive distribution.
As discussed earlier, the base model already exhibits some mathematical reasoning ability, and sequence-level sharpening makes high-probability reasoning paths more likely to be sampled.
We therefore ask whether OPSD likewise increases the probability of tokens that the base model already favors.
We select 2,000 positions from trajectories generated by the base model.
At each position, we hold the prefix fixed and rank tokens by their probability under the base model.
At step~300, the OPSD student and the base model agree on the most likely token at 80.9\% of positions.
Yet across all positions, the mean probability assigned to the base model's top token drops from 64.19\% under the base model to 53.71\% under the student.
The mean probability mass on the base model's top five tokens likewise falls from 87.07\% to 76.11\%.
Over long autoregressive generations, these local shifts may gradually change which reasoning prefixes the model visits.

\paragraph{Privileged information may impair the student's ability to reason independently.}
Given the same prefix $h$, the teacher can read an intermediate conclusion directly from the reference solution $r$, whereas the student must derive it from the problem $x$ and the prefix $h$ alone.
By matching the teacher's next-token distribution $p_T(\cdot\mid x,r,h)$, the student may learn to use that conclusion without learning how to derive it.
For models that generate long chains of thought, Shen et al.~\cite{shenPurifiedOPSDOnPolicy2026} find that even when the teacher sees only the reference solution, its update direction remains closely aligned with the one it provides when it also sees the problem.
Kim et al.~\cite{kimWhyDoesSelfDistillation2026} find that models produce markedly fewer tokens that express uncertainty or prompt verification when they see the full solution.
Peng et al.~\cite{pengDiagnosingMitigatingThinking2026} further show that when the student's top choice is a token that signals reflection and the teacher prefers a different token, these disagreements cluster at positions where the student's predictive entropy is high.
Thus, even with 80.9\% agreement on the top token, a few decisions about whether to backtrack or check a calculation may alter the entire reasoning path.

%% file: resources/fig_opsd_vs_base.tex
\begin{figure}[htbp]
    \centering
    \begin{minipage}[t]{0.520\linewidth}
        \vspace{0pt}
        \centering
        \includegraphics[width=\linewidth]{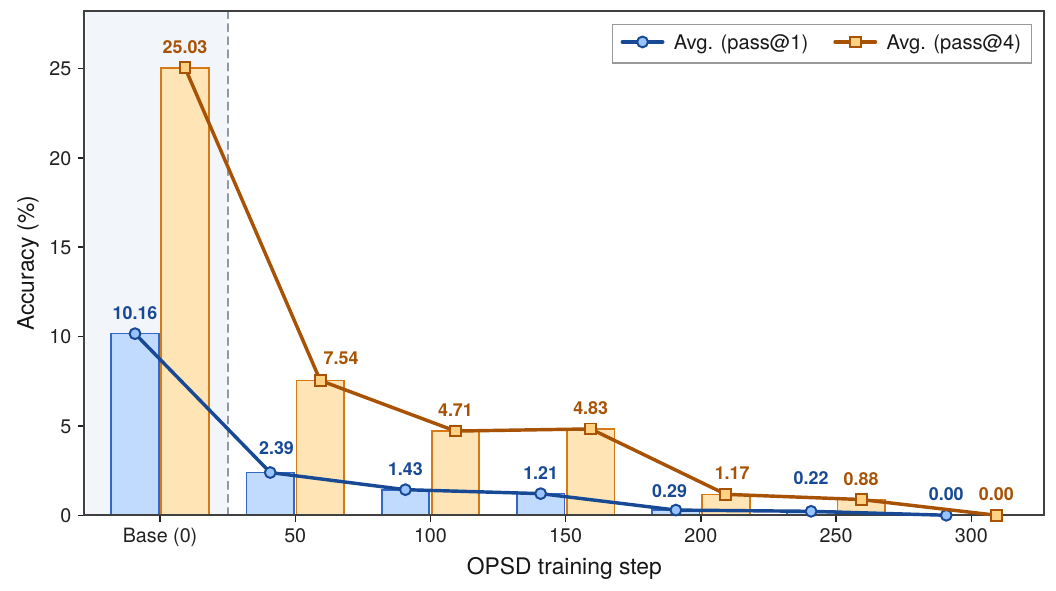}
        \caption{\textbf{All six OPSD checkpoints underperform the base model on both metrics.}
        The dashed line separates Qwen3-4B-Base (step~0, left) from OPSD (steps~50 to~300, right, training seed~0).
        We sample four responses per problem.
        Blue circles trace Avg.~(pass@1) and orange squares trace Avg.~(pass@4).}
        \label{fig:opsd_vs_base}
    \end{minipage}\hfill%
    \input{resources/fig_cross_scale}
\end{figure}

%% file: resources/fig_cross_scale.tex
\begin{minipage}[t]{0.450\linewidth}
    \vspace{0pt}
    \centering
    \includegraphics[width=\linewidth]{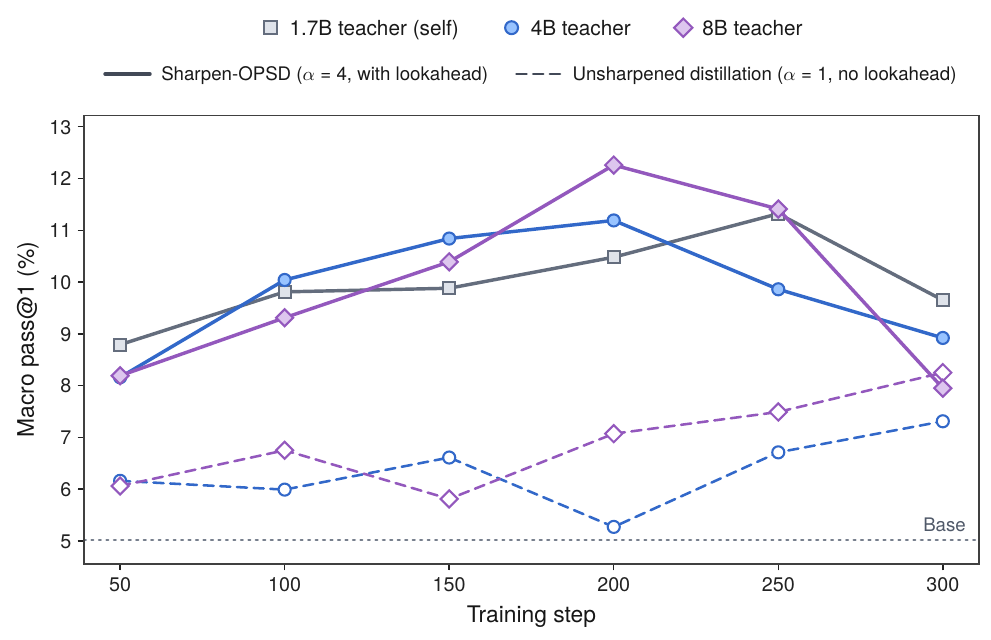}
    \caption{\textbf{Mean pass@1 of the 1.7B student across teacher sizes.}
    Colors and markers identify the teacher. Solid lines with filled markers show Sharpen-OPSD ($\alpha=4$, both lookahead paths). Dashed lines with open markers show unsharpened distillation ($\alpha=1$, no lookahead). The dotted line marks the 1.7B base model.}
    \label{fig:cross_scale}
\end{minipage}

%% file: sections/04_4_cross_scale.tex
\subsection{Cross-Scale Teacher Distillation}
\label{sec:cross_scale}

How does teacher size affect a fixed student?
We initialize the student from Qwen3-1.7B-Base and compare three frozen teachers: a copy of the initial student for self-distillation, Qwen3-4B-Base, and Qwen3-8B-Base.
We train each configuration for 300 steps and evaluate every 50 steps.

For all three Sharpen-OPSD runs, we fix $\alpha=4$ and estimate future mass for each candidate block using $R=2$ continuations of up to $H=16$ tokens each.
For the 4B and 8B teachers, we also run unsharpened distillation with $\alpha=1$ and remove lookahead from both ancestor selection and teacher weighting.
These controls retain on-policy particle generation by the student, blockwise weighting, and ESS-triggered resampling.

Figure~\ref{fig:cross_scale} compares the learning curves of the 1.7B student.
Larger teachers can improve peak performance, but these gains may diminish during later stages of training.

One possible explanation is a mismatch between the teacher and student distributions.
A stronger teacher may initially distinguish promising reasoning paths more accurately among the student's candidates.
However, sharpening multiplies the difference between the teacher's and student's token log probabilities by $\alpha$ in the log importance weight, up to a prefix-dependent normalization term.
With a finite particle budget, a few paths favored by the teacher may then dominate both resampling and blockwise supervision, leaving fewer opportunities to explore other valid solutions.

Future mass may further amplify this mismatch.
It measures how concentrated the frozen teacher's continuation distribution is at a given prefix.
A large teacher may confidently complete a line of reasoning that the student cannot yet follow.
Future mass influences both which prefixes survive and how much weight their blocks receive, but the student never trains directly on the teacher's lookahead continuations.
Over time, the student may therefore learn to produce prefixes that the teacher can complete more readily than the student itself.
In self-distillation, both the sharpened target and the lookahead preferences come from the student's own initial model.
This closer match to the student's capabilities may help sustain performance later in training.

%% file: sections/04_5_ablations.tex
\subsection{Ablation Studies}
\label{sec:lookahead_ablation}

Table~\ref{tab:lookahead_ablation} compares Sharpen-OPSD with three variants that remove the future mass estimate $\widehat{\zeta}_b^{(i)}$ from the ancestor selection probabilities $\rho_b^{(i)}$, the teacher weights $\bar A_b^{(i)}$, or both.
Removing it from both recovers OPPD.
All four configurations use Qwen3-4B-Base with $\beta=1$, length debiasing, and ESS-triggered resampling.
We first average each metric equally over the five benchmarks and then aggregate over three random seeds.

\input{resources/tab_lookahead_ablation}

\filbreak
\paragraph{Lookahead in particle resampling.}
Without lookahead in resampling, ancestor selection depends only on the base weights $W_b^{(i)}$. The teacher still uses future mass to weight each block.
Mean pass@1 falls from 19.04\% to 18.86\%, a drop of 0.18 percentage points.

\paragraph{Lookahead in teacher weighting.}
When only resampling uses lookahead, prefixes with high future mass still receive more opportunities to continue, but future mass no longer affects the teacher weight of the current block.
Mean pass@1 falls to 18.69\%, a drop of 0.35 percentage points.

\paragraph{Joint effect.}
At step~300, using lookahead in both paths yields the highest mean pass@1 (19.04\%). Removing it from both paths gives the lowest mean (18.51\%).

\paragraph{Training dynamics.}
As Figure~\ref{fig:ablation_learning} shows, Sharpen-OPSD achieves the highest mean pass@1 at four of the six checkpoints.
It peaks at 19.43\% at step~250, 1.08 percentage points ahead of the stronger single-path variant (Teacher only).
By step~300, Sharpen-OPSD falls to 19.04\% while Teacher only rises to 18.86\%, narrowing the gap to 0.18 percentage points.

%% file: resources/tab_lookahead_ablation.tex
\begin{figure}[htbp]
    \centering
    \begin{minipage}[t]{0.485\linewidth}
        \vspace{0pt}
        \centering
        \begin{minipage}[c][0.608\linewidth][c]{\linewidth}
            \footnotesize
            \setlength{\tabcolsep}{2pt}
            \renewcommand{\arraystretch}{1.72}
            \begin{tabular*}{\linewidth}{@{\extracolsep{\fill}}lcccc@{}}
                \toprule
                & \multicolumn{2}{c}{Lookahead} & \multicolumn{2}{c}{Average score (\%)} \\
                \cmidrule(lr){2-3}\cmidrule(l){4-5}
                Method & T & R & pass@1 $\uparrow$ & pass@4 $\uparrow$ \\
                \midrule
                OPPD ($\beta=1$) & -- & -- & $18.51\pm1.15$ & $28.92\pm0.55$ \\
                Teacher only & $\checkmark$ & -- & $18.86\pm0.77$ & $29.19\pm0.48$ \\
                Resampling only & -- & $\checkmark$ & $18.69\pm0.70$ & $29.62\pm1.37$ \\
                \textbf{Sharpen-OPSD} & $\checkmark$ & $\checkmark$ & $\mathbf{19.04\pm0.67}$ & $\mathbf{30.68\pm0.44}$ \\
                \bottomrule
            \end{tabular*}
        \end{minipage}
        \vspace{0.8\baselineskip}
        \captionof{table}{\textbf{Qwen3-4B-Base at step~300.}
        T and R denote teacher weighting and resampling. We report means $\pm$ sample standard deviations over three random seeds. Bold marks the best mean. We average paired differences across seeds.}
        \label{tab:lookahead_ablation}
    \end{minipage}\hfill%
    \input{resources/fig_ablation_learning}
\end{figure}

%% file: resources/fig_ablation_learning.tex
\begin{minipage}[t]{0.485\linewidth}
    \vspace{0pt}
    \centering
    \includegraphics[width=\linewidth]{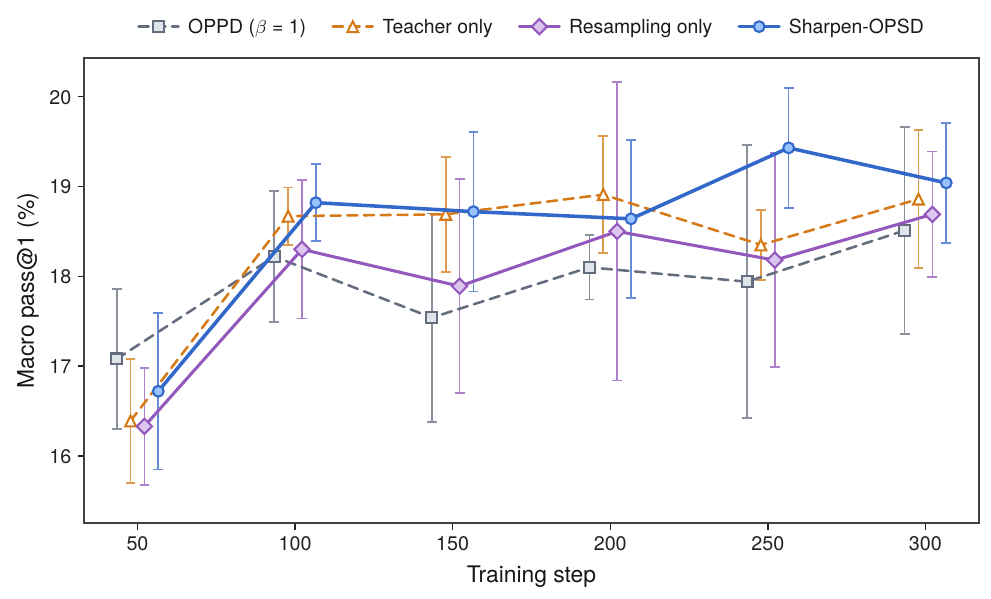}
    \caption{\textbf{Mean pass@1 during training.}
    Colors and markers identify the four configurations. Solid lines use lookahead for resampling, while dashed lines omit it. Error bars show one sample standard deviation across the three seeds.}
    \label{fig:ablation_learning}
\end{minipage}

%% file: sections/02_related_work.tex
\section{Related Work}
\label{sec:related_work}

\paragraph{RLVR and Distribution Sharpening.}
Reinforcement learning with verifiable rewards (RLVR), exemplified by GRPO, DAPO, and DeepSeek-R1, has driven major gains in mathematical and code reasoning~\cite{shaoDeepSeekMathPushingLimits2024,yuDAPOOpenSourceLLM2025,deepseek-aiDeepSeekR1IncentivizingReasoning2025}.
However, recent theoretical and empirical studies indicate that the reasoning improvements from RL post-training and self-improvement stem largely from distribution sharpening within the support of the base model rather than creating entirely new reasoning patterns~\cite{huangSelfImprovementLanguageModels2024,yueDoesReinforcementLearning2025,heRewardingUnlikelyLifting2025}.
This observation motivates post-training methods that target base-distribution sharpening directly without external verifiers or outcome rewards.

\paragraph{Inference-Time Power Sampling and Twisted SMC.}
Formalizing distribution sharpening as the sequence-level power distribution $\pi_\alpha(y \mid x) \propto p_T(y \mid x)^\alpha$, a family of training-free samplers recovers high-quality reasoning paths from a frozen base model through test-time search.
These include MCMC-based sequence resampling~\cite{karanReasoningSamplingYour2025} and its predictive subtree prefetching acceleration~\cite{jiangPreSTOPredictiveSubtree2026}, Scalable Power Sampling (SPS), which estimates a continuation factor for each candidate~\cite{jiScalablePowerSampling2026}, and sequential Monte Carlo (SMC) particle methods such as token-level Power-SMC~\cite{aziziPowerSMCLowLatencySequenceLevel2026} and blockwise future-value-guided APPS~\cite{nguyenModelKnowsDecoder2026}.
The use of lookahead potential functions to correct intermediate particle targets is grounded in twisted SMC~\cite{zhaoProbabilisticInferenceLanguage2024}.
While these methods leave multi-particle or iterative search overhead at test time, Tomihari and Sato~\cite{tomihariPowerDistributionBridges2026} connect the power distribution to self-reward RL and offline power self-distillation, though its offline trajectories remain fixed rather than adapting on-policy as the student evolves.

\paragraph{On-Policy Distillation and Self-Distillation.}
On-policy distillation (OPD) matches a teacher distribution along student-sampled trajectories to mitigate the exposure bias of static offline datasets~\cite{agarwalOnPolicyDistillationLanguage2024,guMiniLLMKnowledgeDistillation2025,luOnPolicyDistillation2025}.
Decoupling trajectory sources from KL direction further shows that on-policy prefixes can be paired with either reverse KL or forward KL to produce stable weighted cross-entropy updates~\cite{zhaoDecouplingKLTrajectories2026}.
To eliminate external teacher models, privileged on-policy self-distillation (OPSD) conditions the same model on reference solutions, verified traces, or textual feedback to serve as a self-teacher~\cite{zhaoSelfDistilledReasonerOnPolicy2026a,hubotterReinforcementLearningSelfDistillation2026,shenfeldSelfDistillationEnablesContinual2026}.
Unlike OPD and privileged OPSD, Sharpen-OPSD requires neither an external teacher nor privileged context, instead using the frozen base model's sequence-level power distribution $\pi_\alpha$ directly as the self-teacher under sequence-level forward-KL matching.

\paragraph{Concurrent Work on On-Policy Power Distillation.}
The concurrent work closest to ours is On-Policy Power Distillation (OPPD) introduced in \emph{Sharpen Without Search}~\cite{potraghlooSharpenSearchOnPolicy2026}, which likewise combines student proposals, the frozen base model's sequence-level power target, SMC resampling, and weighted maximum likelihood to internalize sequence-level sharpening into single-pass decoding.
Viewed through the twisted SMC formulation in Section~\ref{sec:prelim_smc}, the central distinction lies in whether intermediate targets explicitly account for future continuations.
OPPD identifies the suffix value $V_t$ (our $\zeta_\alpha$) but uses untwisted weights ($\psi\equiv1$) to select ancestors. At the end of a block, we estimate $\zeta_\alpha(h'\mid x)$ using short continuations from the tempered teacher proposal $q^\star$. This estimate guides both ancestor selection and the training weight assigned to the block that produced $h'$.

%% file: sections/05_conclusion.tex
\section{Conclusion}
\label{sec:conclusion}

We presented Sharpen-OPSD, an on-policy self-distillation framework that internalizes a frozen base model's sequence-level power distribution into standard single-pass autoregressive decoding without reference answers, automated verifiers, or external teachers.
Centered on online future-mass estimation at block boundaries, our future-mass dual coupling feeds the same short-horizon lookahead signal into both residual-corrected auxiliary particle resampling and blockwise forward-KL distillation, jointly governing prefix exploration and block-level credit assignment during training.
Across multiple base models and challenging mathematical competition benchmarks, Sharpen-OPSD substantially unlocks latent base-model reasoning, outperforms both verifier-supervised GRPO and lookahead-free OPPD, and approaches the accuracy of test-time lookahead search at nearly the inference cost of standard base sampling.
Our ablations show how lookahead affects both prefix survival and block weighting. The peak gains from larger teachers may diminish as training continues.

%% file: sections/appendix.tex
\section{Proofs and Training Algorithm}
\label{app:proofs_and_algorithm}

\subsection{Proof of Theorem~\ref{thm:finite_horizon}}
\label{app:finite_horizon}

Fix a prompt $x$ and an unfinished block-boundary prefix $h$, and suppress $x$.
When $H<B$ and $B$ divides $L_{\max}$, only \texttt{EOS} can end a rollout before the lookahead horizon.
The stopped paths under $q^\star$ are therefore exactly the elements of $\mathcal U_H(h)$, each with positive probability.
For a single rollout,
\[
\mathbb E_{z\sim q^\star(\cdot\mid h)}
\!\left[\frac{p_T(z\mid h)^\alpha}{q^\star(z\mid h)}\right]
=\sum_{z\in\mathcal U_H(h)}p_T(z\mid h)^\alpha
=\zeta_\alpha^{(H)}(h).
\]
Averaging over $R$ rollouts preserves this expectation.
The remaining argument holds for every integer $H\ge 0$ when the truncated tree follows the full stopping rule.

Extending the horizon from $s$ to $s+1$ leaves the contribution of each terminal leaf unchanged.
For each unfinished leaf $z$, the contribution changes from $p_T(z\mid h)^\alpha$ to
\[
p_T(z\mid h)^\alpha\sum_{v\in\mathcal V}p_T(v\mid hz)^\alpha
\le p_T(z\mid h)^\alpha,
\]
since $\alpha>1$ and the next-token probabilities sum to one.
Thus $\zeta_\alpha^{(s)}(h)$ is nonincreasing in $s$.
It starts at $1$ and equals $\zeta_\alpha(h)>0$ for $s\ge L_{\max}-|h|$.

Group the paths in $\mathcal U_{B+H}(h)$ by their first block $a$.
If $ha$ is terminal, the only remaining suffix is the empty string.
Otherwise $|a|=B$ and the remaining suffixes form $\mathcal U_H(ha)$.
Hence
\[
\zeta_\alpha^{(B+H)}(h)
=\sum_{a\in\mathcal A(h;x)}p_T(a\mid h)^\alpha \zeta_\alpha^{(H)}(ha),
\]
which gives the normalizer in Eq.~\eqref{eq:finite_block}.
Dividing Eq.~\eqref{eq:block_power_cond} by Eq.~\eqref{eq:finite_block} cancels $p_T(a\mid h)^\alpha$.
Taking the logarithm and averaging over $a\sim P_h$ gives
\[
D_{\mathrm{KL}}\!\left(P_h\Vert P_h^{(H)}\right)
=\log\frac{\zeta_\alpha^{(B+H)}(h)}{\zeta_\alpha(h)}
-\mathbb E_{a\sim P_h}\!\left[
\log\frac{\zeta_\alpha^{(H)}(ha)}{\zeta_\alpha(ha)}
\right].
\]
Since $\zeta_\alpha^{(H)}(ha)\ge \zeta_\alpha(ha)$ for every $a$, the subtracted expectation is nonnegative.
The first term thus bounds the divergence from above, is nonincreasing in $H$, and vanishes when $B+H\ge L_{\max}-|h|$.
Nonnegativity of KL divergence gives the lower bound.

Finally, $\zeta_\alpha^{(0)}(ha)=1$, so
\[
\frac{P_h(a)}{P_h^{(0)}(a)}
=\frac{\zeta_\alpha(ha)}
{\mathbb E_{a'\sim P_h^{(0)}}[\zeta_\alpha(ha')]}.
\]
Every legal block has positive probability under $P_h^{(0)}$.
The ratio is therefore one for all $a$ if and only if $\zeta_\alpha(ha)$ is constant in $a$.\hfill$\square$

\subsection{Proof of Theorem~\ref{thm:residual}}
\label{app:residual}

Condition on $\mathcal G_b$.
Each copy of particle $i$ has weight $W_b^{(i)}/(N\rho_b^{(i)})$.
Grouping the copies by ancestor and substituting $\mathbb E[C_i\mid\mathcal G_b]=N\rho_b^{(i)}$ gives
\[
\begin{aligned}
\mathbb E\!\left[\sum_{\ell=1}^N U_\ell f(h_b^{\prime(I_\ell)})\,\middle|\,\mathcal G_b\right]
&=\sum_{i=1}^N
\frac{W_b^{(i)}}{N\rho_b^{(i)}} f(h_b^{\prime(i)})\,
\mathbb E[C_i\mid\mathcal G_b]\\
&=\sum_{i=1}^N W_b^{(i)}f(h_b^{\prime(i)}).
\end{aligned}
\]
Taking $f\equiv 1$ gives $\mathbb E[\sum_\ell U_\ell\mid\mathcal G_b]=1$.
The identity applies before normalization. Dividing by the random sum $\sum_\ell U_\ell$ to form $W_b^{+,(\ell)}$ need not preserve it.

For systematic resampling, partition $[0,1)$ into consecutive half-open intervals $J_i$ of lengths $\rho_b^{(i)}$.
Draw a single offset $\xi\sim\mathrm{Unif}[0,1)$ independently of $\mathcal G_b$ and set $g_\ell=(\ell-1+\xi)/N$.
Assign $I_\ell=i$ when $g_\ell\in J_i$.
Each $g_\ell$ is uniform on $A_\ell=[(\ell-1)/N,\ell/N)$, so
\[
\mathbb E[C_i\mid\mathcal G_b]
=\sum_{\ell=1}^N\Pr(g_\ell\in J_i\mid\mathcal G_b)
=N\sum_{\ell=1}^N|A_\ell\cap J_i|
=N|J_i|
=N\rho_b^{(i)}.
\]
Here the $A_\ell$ partition $[0,1)$.
Only the marginal distribution of each $g_\ell$ enters the sum, so the shared offset does not affect the result.\hfill$\square$

\subsection{Training Algorithm}
\label{app:sharpen_algorithm}

\input{resources/algorithm_sharpen_opsd}

%% file: resources/algorithm_sharpen_opsd.tex
\begin{algorithm}[!htbp]
\caption{Sharpen-OPSD training for one prompt}
\label{alg:sharpen_opsd}
\begin{algorithmic}[1]
\Require Prompt $x$, frozen base model $p_T$, student $p_\phi$, exponent $\alpha>1$, particle count $N$, block length $B$, lookahead $(R,H)$, ESS threshold $\kappa$.
\State Freeze the sampling snapshot $\phi_{\mathrm r}\gets\mathrm{sg}(\phi)$.
\State Set $b\gets 1$, $h_1^{(i)}\gets\emptyset$ and $W_0^{+,(i)}\gets 1/N$ for $i=1,\ldots,N$.
\While{unfinished particles remain}
    \State Propose $a_b^{(i)}$ of up to $B$ tokens from $q$ in Eq.~\eqref{eq:student_proposal} for each unfinished particle. Set $a_b^{(i)}\gets\epsilon$ for finished particles and $h_b^{\prime(i)}\gets h_b^{(i)}a_b^{(i)}$ for all $i$.
    \State Score the blocks under $p_T$. Estimate $\widehat{\zeta}_b^{(i)}$ using $R$ rollouts of up to $H$ tokens from $q^\star$ in Eq.~\eqref{eq:future_mass_est}. Set $\widehat{\zeta}_b^{(i)}\gets 1$ at terminal prefixes.
    \State Compute $\widetilde d_b^{(i)}$, $(W_b^{(i)},\rho_b^{(i)})$, and $\bar A_b^{(i)}$ using Eqs.~\eqref{eq:mean_live}, \eqref{eq:base_and_selection_weights}, and \eqref{eq:block_teacher_weights}.
    \If{unfinished particles remain \textbf{and} $\mathrm{ESS}(W_b)<\kappa N$}
        \State Draw $I_{1:N}$ by systematic resampling from $\rho_b$ and compute $W_b^{+,(\ell)}$ using Eq.~\eqref{eq:residual_weights}.
    \Else
        \State Set $I_\ell\gets\ell$ and $W_b^{+,(\ell)}\gets W_b^{(\ell)}$ for all $\ell$.
    \EndIf
    \State Set $h_{b+1}^{(\ell)}\gets h_b^{\prime(I_\ell)}$ for all $\ell$ and advance $b\gets b+1$.
\EndWhile
\State Trace $K_b(\ell)$ for every final trajectory and round. Compute $A_{b,\mathrm{surv}}^{(\ell)}$ and $c_b^{(i)}$ using Eqs.~\eqref{eq:surviving_block_weights} and \eqref{eq:block_credit}.
\State Compute $\mathcal L_{\mathrm{OPSD}}(\phi;x)$ in Eq.~\eqref{eq:sharpen_loss} and backpropagate to update $\phi$.
\end{algorithmic}
\end{algorithm}

%% file: sections/app_b_distribution.tex
\section{Does the Student Move Closer to the Lookahead-Adjusted Power Distribution?}
\label{app:distribution}

The main experiments show that Sharpen-OPSD substantially improves single-pass reasoning without external supervision.
Here we diagnose the mechanism at the token-distribution level to determine whether the student genuinely internalizes the lookahead-adjusted sequence-level power target rather than merely undergoing local confidence inflation.
Specifically, we examine effective sharpening strength, alignment dynamics with the lookahead-adjusted teacher, and lookahead preference beyond local sharpening.

\subsection{Effective Sharpening Strength and On-Policy State Focus}
\label{app:eff_exponent}

If the student truly learns power sharpening of the base distribution, raising the target exponent $\alpha$ should shift its probability mass more systematically toward high-probability base tokens.
To quantify this effect, we fit a weighted linear regression of student log-probabilities onto base log-probabilities at each prefix, weighting tokens by their base probabilities, and define the slope as the effective sharpening exponent $\alpha_{\mathrm{eff}}$.
Whenever $p_\phi(v \mid h) \propto p_T(v \mid h)^\alpha$, this slope equals $\alpha$ exactly.

Figures~\ref{fig:eff_exp_steps} and~\ref{fig:eff_exp_configs} reveal two clear patterns.
First, Sharpen-OPSD produces smooth, controllable progressive sharpening.
Under the default $\alpha = 4$ configuration, $\alpha_{\mathrm{eff}}$ on the student's own contexts rises steadily from 1.00 initially to 2.017 at step~300.
When the target exponent $\alpha$ is set to 1, 2, 4, and 8, the step-300 median $\alpha_{\mathrm{eff}}$ on student contexts increases monotonically to 1.001, 1.690, 2.017, and 2.144, showing that the student responds faithfully to the target sharpening strength and saturates smoothly at large $\alpha$ without collapse.
Second, sharpening concentrates heavily on the student's on-policy state distribution.
At $\alpha = 4$, Sharpen-OPSD reaches $\alpha_{\mathrm{eff}} = 2.017$ on its own generated contexts, well above the 1.457 observed on base contexts; lookahead-free OPPD exhibits a similar gap, at 2.023 versus 1.504.
Because on-policy distillation applies parameter updates exclusively along trajectories traversed by the student, distribution sharpening accumulates preferentially along the model's own reasoning paths.

\input{resources/fig_eff_exp_steps}

\subsection{Alignment Dynamics with the Lookahead-Adjusted Teacher}
\label{app:kl_dynamics}

An increase in $\alpha_{\mathrm{eff}}$ reflects stronger local confidence, but does not by itself verify convergence toward the sequence-level lookahead target.
We therefore track the top-$K$ KL divergence from Sharpen-OPSD to the lookahead-adjusted teacher across training steps on 2,000 fixed base prefixes and 2,000 step-300 student prefixes.

As Figure~\ref{fig:student_kl} shows, alignment across the two prefix sets follows a two-part dynamic.
First, on fixed base prefixes, the KL divergence decreases steadily from 2.920 initially to 2.210 at step~300.
On student prefixes, the divergence already starts at 1.412---less than half the base-prefix value---and falls rapidly to a minimum of 0.722 at step~150.
Thus, training not only pulls the student closer to the teacher on fixed prefixes, but also steers the student's own trajectories into high-certainty regions where the base and target distributions already align closely.
Second, after step~150, although $\alpha_{\mathrm{eff}}$ on student contexts continues rising from 1.775 to 2.017, the KL divergence on student prefixes edges up slightly to 0.782.
Continued late-stage sharpening therefore slightly overshoots the sharpness of the finite-horizon teacher on fixed prefixes, mirroring the mild late-training plateau in Figure~\ref{fig:ablation_learning}.

\input{resources/fig_student_kl}

\subsection{Internalizing Lookahead Preference Beyond Local Sharpening}
\label{app:lookahead_preference}

By the prefix decomposition in Section~\ref{sec:prelim_power}, the token-boundary log probability ratio of the exact sequence-level power distribution relative to the base model comprises both a local sharpening term $(\alpha - 1)\log p_T(v \mid h)$ and a future-mass term $\log \zeta_\alpha(hv)$.
To test whether the student learns a genuine preference for high-future-mass tokens beyond local sharpening, we fit a prefix fixed-effects linear regression across candidate tokens $v$ sharing the same prefix $h$:
\begin{equation}
\log\frac{p_\phi(v \mid h)}{p_T(v \mid h)}
= a_h + \beta_{\mathrm{loc}}(\alpha - 1)\log p_T(v \mid h)
+ \beta_{\mathrm{fut}}\log \widehat{\zeta}_\alpha^{(H)}(hv) + \varepsilon_{h,v},
\label{eq:lookahead_regression}
\end{equation}
where $a_h$ absorbs the prefix-specific normalizing constant, while $\beta_{\mathrm{loc}}$ and $\beta_{\mathrm{fut}}$ measure the student's sensitivity to local base likelihood and future mass, respectively.

Across the two fixed prefix sets from Figure~\ref{fig:student_kl}, the regression estimates and KL comparisons yield two findings.
First, after controlling for local sharpening, the lookahead coefficient $\beta_{\mathrm{fut}}$ of step-300 Sharpen-OPSD is positive on both prefix sets and reaches 0.091 on student prefixes, roughly five times the 0.018 measured on base prefixes.
This confirms that the student goes beyond local temperature scaling and concentrates its future-mass preference along its actual reasoning trajectories.
Second, relative to lookahead-free OPPD, Sharpen-OPSD exhibits stronger lookahead alignment on both prefix sets: $\beta_{\mathrm{fut}}$ rises from 0.017 to 0.018 on base prefixes and from 0.088 to 0.091 on student prefixes, while the top-$K$ KL divergence to the lookahead-adjusted teacher decreases from 2.228 to 2.210 on base prefixes and from 0.838 to 0.782 on student prefixes.

%% file: resources/fig_eff_exp_steps.tex
\begin{figure}[htbp]
    \centering
    \begin{minipage}[t]{0.485\linewidth}
        \vspace{0pt}
        \centering
        \includegraphics[width=\linewidth]{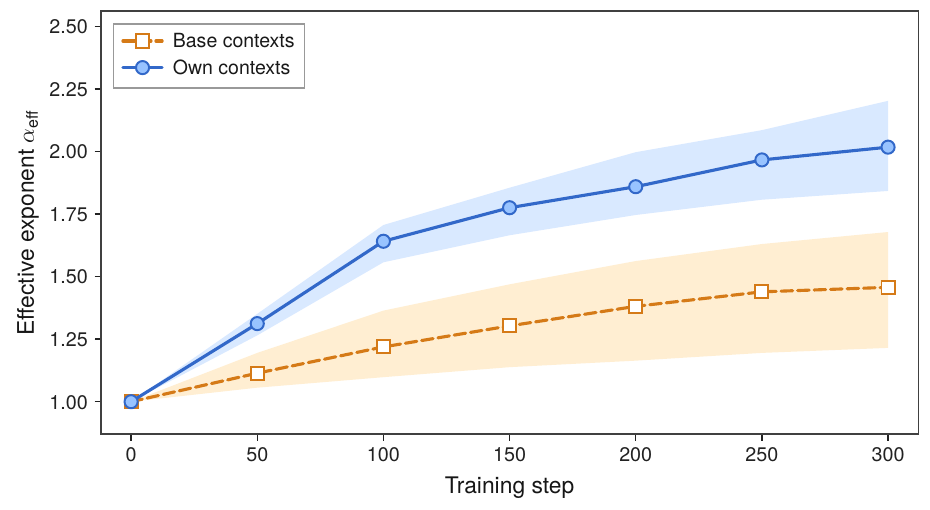}
        \caption{\textbf{Evolution of the effective sharpening exponent $\alpha_{\mathrm{eff}}$ for Sharpen-OPSD ($\alpha=4$) on Qwen3-4B-Base across the 183 test problems, with shaded bands denoting interquartile ranges.}
        The effective exponent on the student's own contexts climbs smoothly and stays well above that on base contexts, showing that sharpening is internalized primarily on states visited on-policy.}
        \label{fig:eff_exp_steps}
    \end{minipage}\hfill%
    \input{resources/fig_eff_exp_configs}
\end{figure}

%% file: resources/fig_eff_exp_configs.tex
\begin{minipage}[t]{0.485\linewidth}
    \vspace{0pt}
    \centering
    \includegraphics[width=\linewidth]{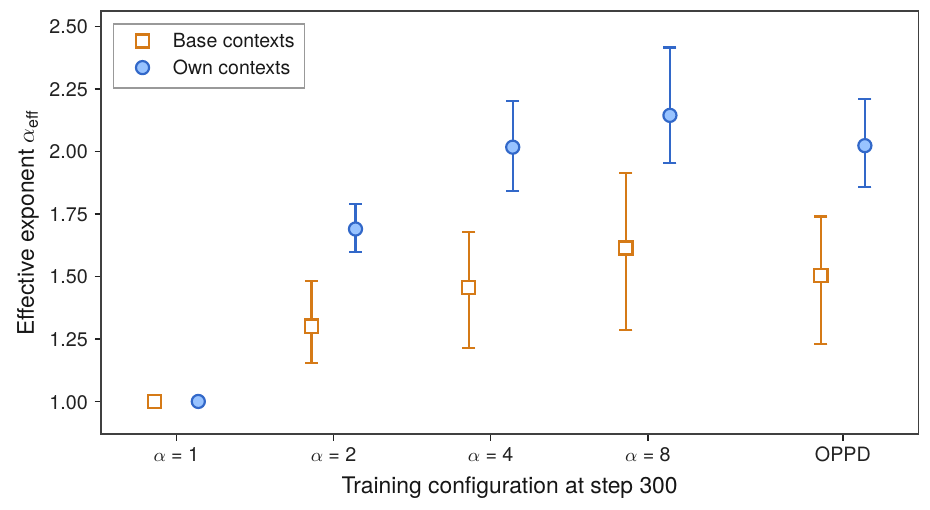}
    \caption{\textbf{Step-300 effective sharpening exponent $\alpha_{\mathrm{eff}}$ for Sharpen-OPSD across target exponents $\alpha$ and lookahead-free OPPD, with error bars showing interquartile ranges over the 183 test problems.}
    On student contexts, $\alpha_{\mathrm{eff}}$ grows monotonically with $\alpha$ before saturating at high $\alpha$, and exceeds base contexts in every configuration.}
    \label{fig:eff_exp_configs}
\end{minipage}

%% file: resources/fig_student_kl.tex
\begin{figure}[htbp]
    \centering
    \includegraphics[width=0.55\linewidth]{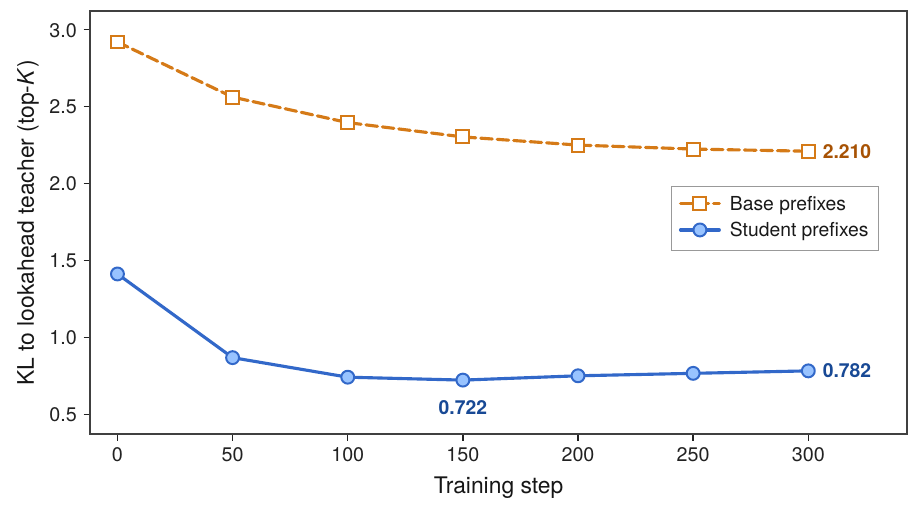}
    \caption{\textbf{Evolution of top-$K$ KL divergence from Sharpen-OPSD to the lookahead-adjusted teacher on 2,000 fixed base prefixes and 2,000 step-300 student prefixes.}
    Divergence declines substantially on both prefix sets while starting lower and finishing tighter on student prefixes, indicating that on-policy training guides the student into reasoning regions better aligned with the lookahead target.}
    \label{fig:student_kl}
\end{figure}

%% file: sections/app_c_budget_hparams.tex
\section{Lookahead Budget and Hyperparameter Sensitivity}
\label{app:budget_hparams}

This section examines how lookahead budget allocation and core training hyperparameters affect Sharpen-OPSD.
We first run an offline diagnostic on fixed candidate sets to separate how the lookahead horizon $H$ and the rollout count $R$ influence future-mass estimation, and then conduct one-factor-at-a-time online ablations over lookahead budget, sharpening exponent $\alpha$, particle count $N$, and block size $B$ to assess single-pass decoding accuracy.

\subsection{Offline Lookahead Budget Allocation: Longer Horizons Outperform More Rollouts}
\label{app:offline_budget}

Given a per-block lookahead token budget of $H \times R$, compute can be allocated either to a longer single-rollout horizon $H$ or to more independent rollouts $R$.
To separate these two levers, we fix 600 decision points across 200 problems, each containing 16 candidate blocks, and construct a high-budget reference ranking with $H = 256$ and $R = 64$.
We evaluate each budget configuration by its Spearman rank correlation against the reference ranking and by its AUC for predicting continuation correctness.

Tables~\ref{tab:offline_spearman} and~\ref{tab:offline_auc} reveal a consistent pattern: under equal lookahead budgets, extending the horizon $H$ yields far larger gains than increasing the rollout count $R$.
At a nominal budget of 32 tokens, shifting from $H = 4, R = 8$ to $H = 16, R = 2$ raises Spearman rank correlation from 0.2298 to 0.3316; at a 128-token budget, moving from $H = 16, R = 8$ to $H = 64, R = 2$ lifts correlation further from 0.3354 to 0.4976.
By contrast, holding $H = 4$ or $H = 16$ fixed while scaling $R$ from 1 to 8 leaves rank correlation nearly stagnant.
The AUC for predicting final continuation correctness behaves identically: fixing $R = 2$ and extending $H$ from 4 to 16 and 64 raises AUC from 0.5768 to 0.5800 and 0.5886, whereas varying $R$ at fixed $H = 16$ keeps AUC within 0.5798 to 0.5804.
Theorem~\ref{thm:finite_horizon} bounds the KL divergence between the exact and truncated block conditionals. Increasing $H$ tightens this bound, whereas increasing $R$ reduces Monte Carlo variance at a fixed horizon.
When the horizon is too short, adding rollouts merely estimates a biased short-horizon target more accurately.

\input{resources/tab_offline_spearman}

\subsection{Lookahead Budget and Hyperparameter Sensitivity in Online Training}
\label{app:online_hparams}

While offline ranking holds the candidate pool fixed, online lookahead and training hyperparameters also reshape particle trajectories and the prefixes visited by the student.
Starting from the default Qwen3-4B-Base configuration of $H = 16, R = 2, N = 16, B = 64, \alpha = 4$, we vary one hyperparameter at a time under a single shared random seed  and report step-300 single-pass decoding accuracy in Table~\ref{tab:online_hparams}.

\input{resources/tab_online_hparams}

Table~\ref{tab:online_hparams} highlights three main takeaways.First, extending the lookahead horizon consistently benefits online training, although budget trade-offs diverge slightly between online and offline metrics.
Holding $R = 2$ fixed and increasing $H$ from 4 to 16 and 64 raises average pass@1 steadily from 17.72\% to 18.54\% and 19.65\%, and lifts pass@4 from 28.36\% to 30.24\% and 31.40\%, confirming that an overly short horizon degrades both single-pass accuracy and multi-sample coverage.
At the same 128-token nominal budget, the longer-horizon configuration $H = 64, R = 2$ dominates the offline diagnostics in Tables~\ref{tab:offline_spearman} and~\ref{tab:offline_auc}, whereas at step~300 of online training it splits the metrics with $H = 16, R = 8$: the longer horizon attains higher pass@4 at 31.40\% versus 30.53\%, while more rollouts yield higher pass@1 at 20.24\% versus 19.65\%.
Similarly, varying $R$ at fixed $H = 16$ does not move either metric strictly monotonically because online lookahead not only re-ranks current blocks but also alters downstream prefix distributions via resampling.

Second, sequence-level sharpening is indispensable for reasoning gains, whereas excessive sharpening slightly narrows exploration coverage.
At $\alpha = 1$, the target collapses to the unsharpened base model $p_T$ with unit future mass everywhere, and step-300 pass@1 and pass@4 drop to 9.30\% and 20.98\%---below the untrained base model---confirming that sharpening with $\alpha > 1$ is essential.
Both $\alpha = 2$ and $\alpha = 4$ sustain strong accuracy; raising the exponent further to $\alpha = 8$ lowers pass@1 slightly to 18.36\% and pass@4 to 29.53\%, as sharper weight concentration mildly reduces multi-path diversity.

Third, Sharpen-OPSD remains broadly robust across particle count $N$ and block size $B$, reflecting a trade-off between coverage and intervention granularity.
Increasing $N$ from 8 to 16 and 32 raises pass@4 monotonically from 29.03\% to 30.24\% and 30.41\%, expanding multi-sample coverage, whereas step-300 pass@1 declines to 17.31\% at $N = 32$ rather than improving in lockstep.
Across block sizes, performance stays consistently strong: refining the block size to $B = 32$ allows more frequent lookahead evaluation and resampling, pushing pass@4 to a table-high 32.74\% alongside 19.85\% pass@1, while enlarging to $B = 128$ still maintains 19.38\% pass@1 and 31.91\% pass@4.

%% file: resources/tab_offline_spearman.tex
\begin{table}[htbp]
    \centering
    \begin{minipage}[t]{0.485\linewidth}
        \vspace{0pt}
        \centering
        \caption{\textbf{Spearman rank correlation between candidate-block rankings under each lookahead configuration and the high-budget reference ranking, averaged over three independent sampling runs across an average of 566 valid decision points (default in bold).}
        Under equal token budgets, extending the horizon $H$ improves ranking quality far more than increasing the rollout count $R$.}
        \label{tab:offline_spearman}
        \footnotesize
        \setlength{\tabcolsep}{4pt}
        \begin{tabular}{rrrrr}
            \toprule
            Horizon $H$ & $R=1$ & $R=2$ & $R=4$ & $R=8$ \\
            \midrule
            4  & 0.2300 & 0.2311          & 0.2308 & 0.2298 \\
            16 & 0.3289 & \textbf{0.3316} & 0.3352 & 0.3354 \\
            64 & 0.4755 & 0.4976          & 0.5134 & 0.5229 \\
            \bottomrule
        \end{tabular}
    \end{minipage}\hfill%
    \input{resources/tab_offline_auc}
\end{table}

%% file: resources/tab_offline_auc.tex
\begin{minipage}[t]{0.485\linewidth}
    \vspace{0pt}
    \centering
    \caption{\textbf{AUC of candidate-block scores for predicting final continuation correctness across lookahead configurations, averaged over three independent sampling runs on 600 decision points (default in bold).}
    AUC rises steadily with the lookahead horizon $H$ while remaining largely insensitive to the rollout count $R$.}
    \label{tab:offline_auc}
    \footnotesize
    \setlength{\tabcolsep}{4pt}
    \begin{tabular}{rrrrr}
        \toprule
        Horizon $H$ & $R=1$ & $R=2$ & $R=4$ & $R=8$ \\
        \midrule
        4  & 0.5768 & 0.5768          & 0.5768 & 0.5768 \\
        16 & 0.5804 & \textbf{0.5800} & 0.5798 & 0.5798 \\
        64 & 0.5896 & 0.5886          & 0.5881 & 0.5877 \\
        \bottomrule
    \end{tabular}
\end{minipage}

%% file: resources/tab_online_hparams.tex
\begin{table}[htbp]
    \centering
    \caption{\textbf{Step-300 five-benchmark average pass@1 and pass@4 (\%) on Qwen3-4B-Base under one-factor-at-a-time ablations at evaluation temperature $\tau=1$, modifying a single hyperparameter from the default $H=16, R=2, N=16, B=64, \alpha=4$.}
    Apart from removing sharpening or using an overly short horizon, Sharpen-OPSD preserves robust gains across a wide hyperparameter range.}
    \label{tab:online_hparams}
    \footnotesize
    \renewcommand{\arraystretch}{1.05}
    \begin{tabular}{lrrr}
        \toprule
        Hyperparameter & Value & Avg.\ (pass@1) $\uparrow$ & Avg.\ (pass@4) $\uparrow$ \\
        \midrule
        Default          & All default & 18.54 & 30.24 \\
        Horizon $H$      & 4           & 17.72 & 28.36 \\
        Horizon $H$      & 64          & 19.65 & 31.40 \\
        Rollouts $R$     & 1           & 19.58 & 31.65 \\
        Rollouts $R$     & 8           & 20.24 & 30.53 \\
        Exponent $\alpha$ & 1          &  9.30 & 20.98 \\
        Exponent $\alpha$ & 2          & 18.64 & 31.15 \\
        Exponent $\alpha$ & 8          & 18.36 & 29.53 \\
        Particles $N$    & 8           & 19.01 & 29.03 \\
        Particles $N$    & 32          & 17.31 & 30.41 \\
        Block size $B$   & 32          & 19.85 & 32.74 \\
        Block size $B$   & 128         & 19.38 & 31.91 \\
        \bottomrule
    \end{tabular}
\end{table}

%% file: sections/app_d_cases_ranks.tex
\section{Candidate Reranking and Student Distribution Analysis}
\label{app:cases_ranks}

This appendix dissects how Sharpen-OPSD operates during training and inference at two levels: microscopic block-level candidate reranking and macroscopic token probability allocation.
We first examine concrete block-level examples to show how lookahead and soft-weight resampling jointly filter candidate branches, and then inspect on fixed prefixes how the trained student reshapes the base model's token distribution.

\subsection{Case Studies of Block-Level Candidate Reranking}
\label{app:case_studies}

To illustrate how the future-mass estimate $\widehat{\zeta}_b^{(i)}$ reranks the 16 parallel candidate blocks within a single round, Figures~\ref{fig:case_4008} and~\ref{fig:case_4001} compare teacher weight distributions before and after lookahead for two representative blocks, alongside whether each slot is selected during resampling and how many surviving descendants reach a correct answer.

Figure~\ref{fig:case_4008} shows a clear case in which lookahead corrects a bias in local likelihood scoring.
In Question~4008, block~11, scoring solely by local power increments places slot~11 at the highest teacher weight and leaves slot~15 substantially lower.
Yet along the final trajectories, only 3 of slot~11's 5 surviving descendants are correct (60\% accuracy), whereas all 10 surviving descendants of slot~15 are correct.
After incorporating short-horizon lookahead, the teacher weights promote slot~15 to first place and substantially downweight slot~11, while none of the remaining 13 low-weight candidates are selected.
When local likelihood and long-horizon derivation quality diverge, future mass anticipates the convergence advantage of downstream continuations and steers both resampling slots and blockwise distillation supervision toward the more reliable branch.

Because short-horizon lookahead estimates future mass online without a verifier using only $H=16$ and $R=2$, reranking noise can still occur on individual blocks; Figure~\ref{fig:case_4001} illustrates such a case in Question~4001, block~3.
Here, lookahead shifts the highest weight from slot~7, whose 6 surviving descendants are all correct, to slot~13, where only 3 of 8 surviving descendants are correct.
Two mechanisms prevent such single-block fluctuations from destabilizing training.
First, Sharpen-OPSD uses soft weighting and stochastic systematic resampling rather than greedy pruning: after lookahead adjustment, slot~7 retains a substantial weight above $10^{-1}$ and is preserved by resampling, allowing both its 6 correct descendants and the 2 correct descendants of slot~15 to continue.
Second, across training as a whole, positive corrections outweigh single-block noise: across all mixed correct-and-incorrect blocks among the 7,447 training blocks, lookahead yields a net positive gain in the weight assigned to correct descendants, increasing it by $+0.00544$ during the warm-up phase and by $+0.02179$ during the steady-state phase.

\input{resources/fig_case_4008}

\subsection{In-Support Reshaping of Token Probability Mass}
\label{app:token_ranks}

To verify whether Sharpen-OPSD sharpens effectively within the support of the base distribution rather than drifting away from it, we evaluate on the 2,000 fixed base prefixes and 2,000 step-300 student prefixes from Figure~\ref{fig:student_kl}.
At each prefix, we rank tokens in descending order of base-model probability and measure the probability mass that each model assigns to each rank bucket.

Figures~\ref{fig:base_ranks} and~\ref{fig:student_ranks} reveal three consistent distributional mechanisms.
First, Sharpen-OPSD compresses tail noise strictly within the high-probability support of the base model.
On base prefixes, Sharpen-OPSD raises the mean probability assigned to the base model's top-ranked token from 63.19\% to 71.18\% and lifts cumulative top-5 probability mass from 86.49\% to 92.84\%, while cutting tail probability mass beyond rank~5 nearly in half, from 13.51\% to 7.16\%.
In direct contrast to the degradation of privileged OPSD in Section~\ref{sec:opsd_degradation}---which erodes high-probability base tokens and destabilizes reasoning---Sharpen-OPSD systematically reinforces high-confidence paths while preserving the base model's reasoning backbone.

Second, on-policy trajectories generated by the trained student enter reasoning regions with markedly higher certainty.
Comparing Figures~\ref{fig:base_ranks} and~\ref{fig:student_ranks}, when evaluation prefixes switch to those generated by step-300 Sharpen-OPSD, even the untrained base model exhibits substantially higher predictive certainty: its rank-1 probability rises from 63.19\% to 70.27\%, and its cumulative top-5 probability mass jumps from 86.49\% to 95.76\%.
This aligns with the theoretical characterization of future mass $\zeta_\alpha(h \mid x)$ in Section~\ref{sec:prelim_power}, where higher future mass corresponds to more concentrated suffix distributions, indicating that Sharpen-OPSD does not merely sharpen at isolated positions but actively steers generation toward reasoning paths where the base model itself is more certain and downstream continuations are more convergent.

Third, comparing OPPD and Sharpen-OPSD reveals a clear rank reversal across the two prefix sets.
On base prefixes, Sharpen-OPSD assigns 92.84\% cumulative top-5 probability mass, slightly below OPPD's 92.98\%, showing that it does not apply more aggressive, indiscriminate compression on off-policy prefixes.
On the on-policy prefixes actually visited by the student, however, Sharpen-OPSD overtakes OPPD on both rank-1 probability (78.35\% vs.\ 78.06\%) and cumulative top-5 mass (99.03\% vs.\ 98.89\%), compressing tail mass beyond rank~5 to 0.97\% (below 1\%).
Thus, Sharpen-OPSD's single-pass advantage over lookahead-free OPPD does not come from harsher local sharpening, but from future-mass-guided selective focusing onto higher-potential trajectories.

\input{resources/fig_base_ranks}

%% file: resources/fig_case_4008.tex
\begin{figure}[htbp]
    \centering
    \begin{minipage}[t]{0.485\linewidth}
        \vspace{0pt}
        \centering
        \includegraphics[width=\linewidth]{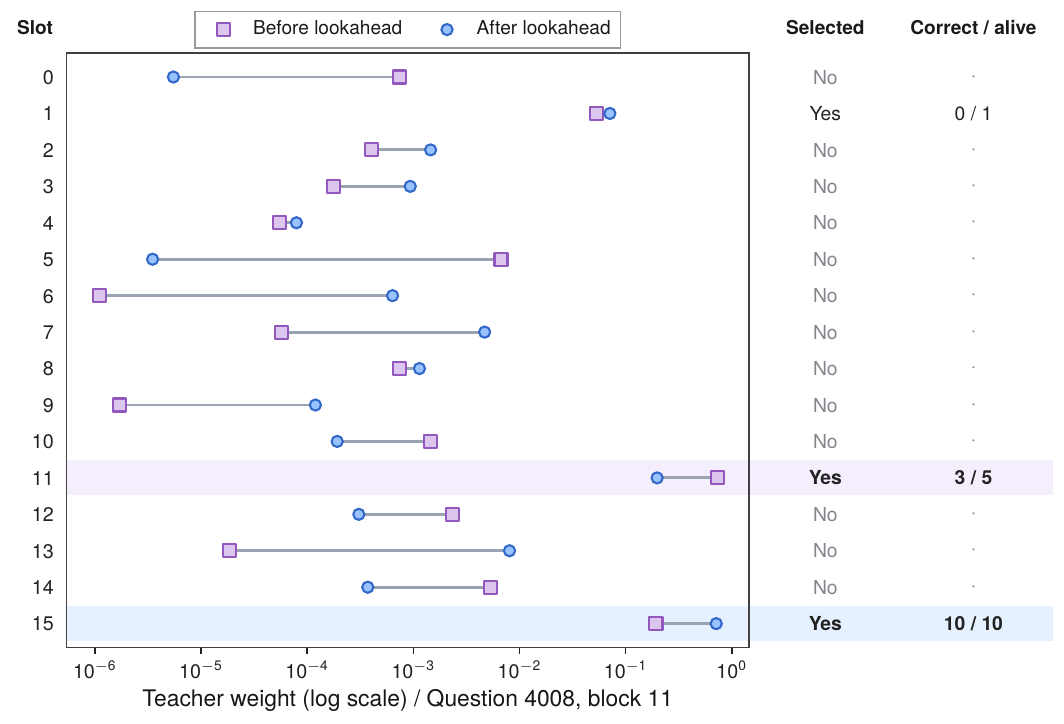}
        \caption{\textbf{Teacher weights before and after lookahead across the 16 parallel particle slots in Question~4008, block~11 (log scale), with resampling selection and correct-over-alive descendant counts shown on the right.} Lookahead shifts the top weight from slot~11 (60\% accuracy) to slot~15 (all 10 surviving descendants correct), accurately identifying the higher-potential reasoning branch.}
        \label{fig:case_4008}
    \end{minipage}\hfill%
    \input{resources/fig_case_4001}
\end{figure}

%% file: resources/fig_case_4001.tex
\begin{minipage}[t]{0.485\linewidth}
    \vspace{0pt}
    \centering
    \includegraphics[width=\linewidth]{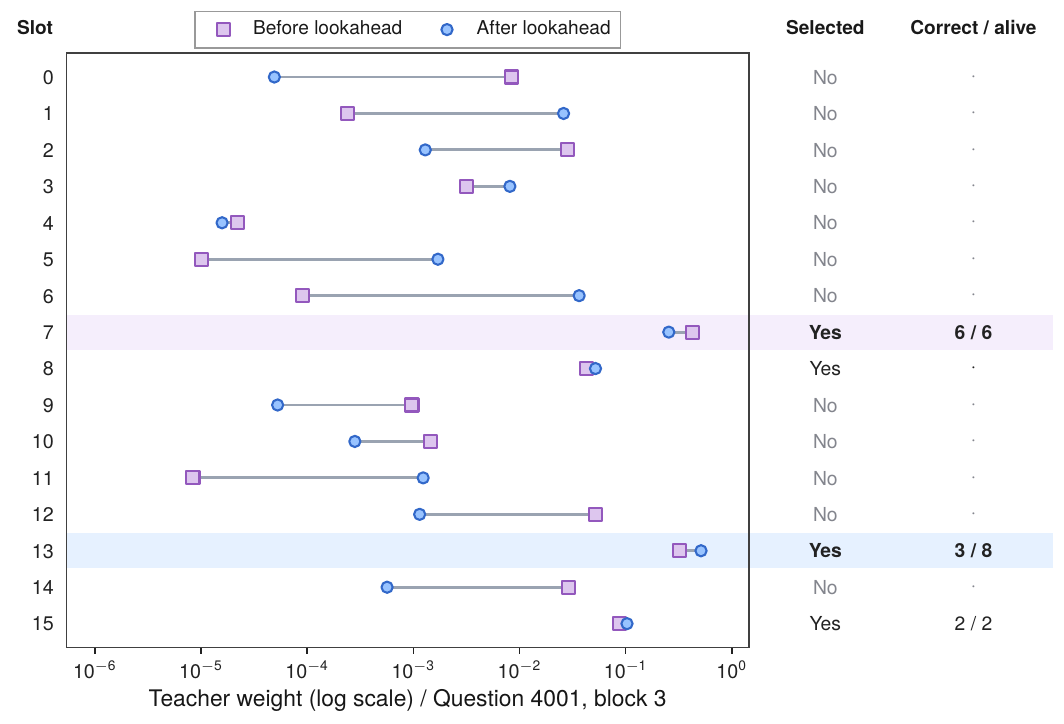}
    \caption{\textbf{Teacher weights before and after lookahead across the 16 parallel particle slots in Question~4001, block~3, using the same legend and right-hand annotations as Figure~\ref{fig:case_4008}.} Although single-block estimation noise moves the top weight from slot~7 to slot~13, soft-weight resampling preserves both all-correct slots (slot~7 and slot~15) and prevents premature pruning of strong branches.}
    \label{fig:case_4001}
\end{minipage}

%% file: resources/fig_base_ranks.tex
\begin{figure}[htbp]
    \centering
    \begin{minipage}[t]{0.485\linewidth}
        \vspace{0pt}
        \centering
        \includegraphics[width=\linewidth]{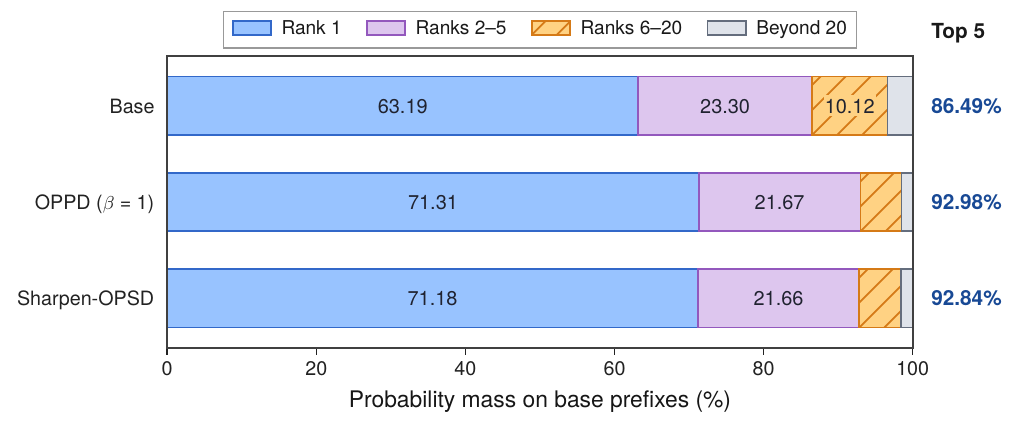}
        \caption{\textbf{Probability mass allocated to base-model token rank buckets by Base, OPPD ($\beta = 1$), and step-300 Sharpen-OPSD across 2,000 fixed base prefixes, with cumulative top-5 mass shown on the right.} Sharpen-OPSD cuts tail mass beyond rank~5 nearly in half, reshaping the distribution strictly within the base model's high-probability support.}
        \label{fig:base_ranks}
    \end{minipage}\hfill%
    \input{resources/fig_student_ranks}
\end{figure}

%% file: resources/fig_student_ranks.tex
\begin{minipage}[t]{0.485\linewidth}
    \vspace{0pt}
    \centering
    \includegraphics[width=\linewidth]{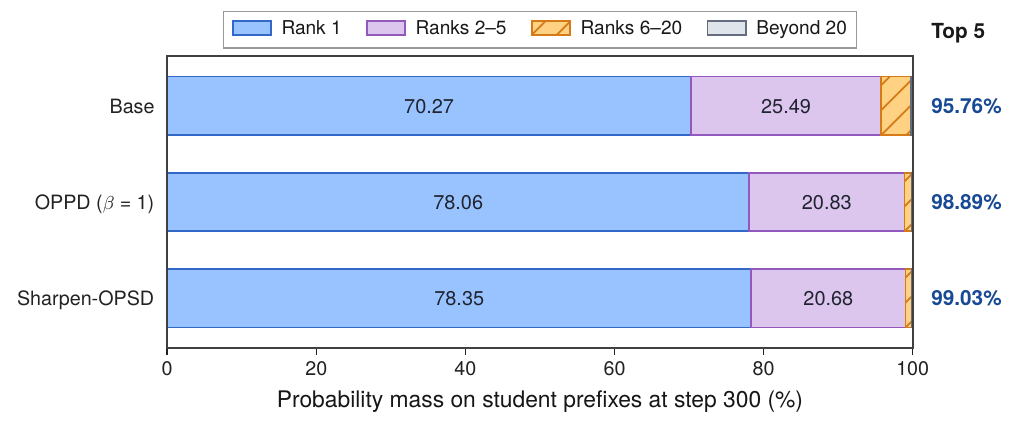}
    \caption{\textbf{Probability mass allocated to base-model token rank buckets by each model across 2,000 step-300 student prefixes, with token ranks determined by base-model probability.} Even the untrained base model exhibits higher certainty in this trajectory region, while Sharpen-OPSD further concentrates top-5 probability mass to 99.03\% and surpasses OPPD on both rank-1 and top-5 mass.}
    \label{fig:student_ranks}
\end{minipage}

%% file: sections/app_e_dual_coupling.tex
\section{Why Both Teacher Weighting and Particle Resampling Need Lookahead}
\label{app:dual_coupling}

In Table~\ref{tab:lookahead_ablation}, mean pass@1 is highest when both resampling and teacher weighting use lookahead.
How can the same future-mass estimate $\widehat{\zeta}_b^{(i)}$ affect learning through two different paths?

\subsection{Role Separation Between Lineage Survival and Block-Level Credit Assignment}
\label{app:role_separation}

From the derivation in Section~\ref{sec:method_loss} (Eq.~\eqref{eq:block_credit}), the aggregate supervision coefficient of candidate block $i$ at round $b$ in the final loss is
$c_b^{(i)} = S_b^{(i)}\bar A_b^{(i)} / \sum_{m=1}^{N} S_b^{(m)}\bar A_b^{(m)}$.
This multiplicative structure separates the responsibilities of the two lookahead paths inside the training loop.
First, whether a candidate block receives any gradient at all depends on its surviving descendant count $S_b^{(i)}$ after subsequent resampling rounds: once a candidate block is eliminated so that $S_b^{(i)} = 0$, it contributes nothing to parameter updates even if teacher weights $\bar A_b^{(i)}$ rank it first.
Likewise, when all final trajectories collapse to a single ancestor, that ancestor's supervision coefficient is identically $1$, rendering teacher weighting completely inactive.
Second, whenever multiple ancestors leave surviving descendants in round $b$, teacher weights $\bar A_b^{(i)}$ redistribute distillation strength across those surviving branches according to block likelihood and future mass, providing finer-grained block-level credit assignment than descendant counts $S_b^{(i)}$ alone.

\subsection{Fixed-Lineage Replay: Why Teacher Weighting Alone Cannot Bypass Lineage Filtering}
\label{app:fixed_lineage_replay}

To quantify how strongly resampling lineages constrain teacher-only lookahead, we perform a fixed-lineage replay experiment across three independent training runs of Qwen3-4B-Base.
Holding the realized descendant counts $S_b^{(i)}$ fixed, we compute two sets of teacher weights, $\bar A_{b,0}^{(i)}\propto\exp(\widetilde d_b^{(i)})$ and $\bar A_{b,1}^{(i)}\propto\exp(\widetilde d_b^{(i)})\widehat{\zeta}_b^{(i)}$. The second subscript indicates whether lookahead is off ($0$) or on ($1$). Substituting each set into Eq.~\eqref{eq:block_credit} gives the coefficient vectors $c_{b,0}$ and $c_{b,1}$. We measure each shift using $\mathrm{TV}(u,v)=\frac12\sum_i|u_i-v_i|$.

\input{resources/tab_lineage_replay}

The replay results in Table~\ref{tab:lineage_replay} reveal two complementary reasons why both lookahead paths must operate together.
First, lineage filtering heavily attenuates the transmission of teacher weighting.
Across all 22,394 blocks pooled over the three independent runs, lookahead induces substantial reranking in block-level teacher weights, with a mean total variation distance of 0.16125; yet after filtering through the realized descendant counts, this shift drops sharply to 0.03698 in the final supervision coefficients, retaining only about 22.9\% of the original change.
Part of this attenuation stems from the 37.97\% single-ancestor blocks, where the supervision coefficient is completely fixed by the resampling lineage and the total variation distance is identically zero.
Even across the remaining 62.03\% multi-ancestor blocks, eliminated candidates are zeroed out and surviving branches are reweighted by descendant counts, compressing the mean supervision-coefficient total variation distance to approximately 0.060.
Once resampling eliminates a prefix, changing its teacher weight cannot restore its contribution to the loss.

Second, when multiple ancestors survive, teacher weighting can still redistribute supervision among them.
Resampling determines which blocks survive and how many descendants they leave. Teacher weighting determines how much credit each surviving block receives for a given descendant count.

%% file: resources/tab_lineage_replay.tex
\begin{table}[htbp]
    \centering
    \caption{\textbf{Effect of lookahead on teacher weights and final supervision coefficients in the fixed-lineage replay experiment on Qwen3-4B-Base, with the Total row weighted by block counts across the three independent runs and summary comparison values in bold.} After filtering through surviving descendant counts, lookahead-induced reranking in teacher weights attenuates to less than one-quarter in final supervision coefficients, showing that teacher weighting alone cannot substitute for lookahead in resampling.}
    \label{tab:lineage_replay}
    \small
    \setlength{\tabcolsep}{5pt}
    \begin{tabular}{lrrrrr}
        \toprule
        & & \multicolumn{2}{c}{Single-ancestor} & \multicolumn{2}{c}{Mean TV distance} \\
        \cmidrule(lr){3-4}\cmidrule(l){5-6}
        Run & Blocks & Blocks & Share & Teacher weight & Supervision coeff. \\
        \midrule
        Run 1 & 7,510 & 2,892 & 38.51\% & 0.16140 & 0.03753 \\
        Run 2 & 7,407 & 2,671 & 36.06\% & 0.16257 & 0.03828 \\
        Run 3 & 7,477 & 2,940 & 39.32\% & 0.15979 & 0.03516 \\
        \midrule
        Total & 22,394 & 8,503 & 37.97\% & \textbf{0.16125} & \textbf{0.03698} \\
        \bottomrule
    \end{tabular}
\end{table}

%% file: sections/app_f_compute.tex
\section{Computational Cost of Training and Inference}
\label{app:compute}

A central motivation for converting test-time search into training-time self-distillation is to trade a bounded one-time training cost for minimal single-pass decoding overhead at test time.
This appendix quantifies the computational efficiency of Sharpen-OPSD in terms of both training lookahead overhead and test-time inference cost.

\subsection{Training Lookahead Overhead and Compute Efficiency}
\label{app:train_compute}

To measure the extra training cost introduced by short-horizon lookahead, we compare default 16-particle Sharpen-OPSD against lookahead-free 16-particle OPPD on Qwen3-4B-Base.
To test whether investing additional compute directly into more particles is as effective, we also include a 24-particle OPPD baseline; all three configurations are run with a single shared random seed and evaluated every 50 steps.

Figures~\ref{fig:train_gpu} and~\ref{fig:train_teacher_budget} highlight two key training-efficiency properties.
First, at fixed particle count $N = 16$, short-horizon lookahead incurs only a modest wall-clock overhead while delivering smoother and higher accuracy.
Over 300 training steps, Sharpen-OPSD generates 3.4321 million additional lookahead tokens, raising cumulative training time modestly from 6.12 GPU hours for 16-particle OPPD to 7.01 GPU hours, an increase of 14.5\%.
In return, five-benchmark Avg.\ (pass@1) at step~300 rises from 17.22\% to 18.54\%, with Sharpen-OPSD ahead at five of the six checkpoints and following a substantially smoother trajectory than the strongly oscillatory 16-particle OPPD curve.
Only at step~250 does 16-particle OPPD reach 19.68\%, slightly above Sharpen-OPSD's 19.35\%.

Second, at matched wall-clock compute or teacher-token budget, investing in short-horizon lookahead is markedly more cost-effective than expanding the particle count.
As shown in Figure~\ref{fig:train_teacher_budget}, by step~300, 16-particle Sharpen-OPSD and 24-particle OPPD process comparable cumulative teacher tokens---10.7582 million versus 11.2441 million, only 4.3\% fewer for Sharpen-OPSD.
In actual training time, however, 16-particle Sharpen-OPSD requires only 7.01 GPU hours, saving 41.8\% compared with 24-particle OPPD's 12.05 GPU hours.
This gap arises because increasing the particle count proportionally inflates both student rollout generation and gradient backpropagation, whereas lookahead rollouts execute purely as gradient-free forward passes on the frozen base model.
Throughout the entire 2 to 7 GPU-hour window in Figure~\ref{fig:train_gpu}, Sharpen-OPSD remains above both OPPD curves, reaching by step~200 in under 5 GPU hours a peak comparable to the 19.64\% that 24-particle OPPD achieves only after 12.05 GPU hours.
These results also show that measuring compute solely by teacher token count substantially underestimates the real wall-clock cost of scaling particle count.

\input{resources/fig_train_gpu}

\subsection{Inference Cost Amortization and Single-Pass Decoding Advantage}
\label{app:infer_compute}

To measure how much of the gain from test-time search is retained after self-distillation, we compare five inference methods on Qwen3-4B-Base across the 183 competition problems under a unified 3,072-token generation limit (4 samples per problem): standard base sampling ($\tau = 1$, top-$k = 50$, top-$p = 1$), low-temperature base sampling ($\tau = 0.25$), test-time search with Power-SMC (64 particles, block size 128, top-$p = 0.9$) and direct sampling from the Sharpen-OPSD teacher, and the step-300 Sharpen-OPSD student decoded in a single pass at $\tau = 1$ without particle search.

As shown in Table~\ref{tab:inference_cost}, at the same temperature $\tau = 1$, self-distillation lifts five-benchmark Avg.\ (pass@1) from 9.83\% to 18.29\% and Avg.\ (pass@4) from 23.06\% to 27.19\%.
Even when base sampling temperature is lowered to $\tau = 0.25$, the student still leads by 4.06 percentage points in pass@1 (18.29\% vs.\ 14.23\%) and 1.84 percentage points in pass@4 (27.19\% vs.\ 25.35\%).
Meanwhile, the student's truncation rate drops to 10.38\%, nearly half that of Power-SMC (18.72\%) and direct teacher sampling (20.08\%), while per-answer cost stays nearly identical to standard base sampling: average forward tokens increase from 1,702.8 to 1,743.2 (+2.4\%) and latency from 18.36 to 19.18 seconds (+4.5\%).

Test-time search still retains an accuracy advantage.
The student trails Power-SMC and direct teacher sampling by 1.65 and 2.57 percentage points in pass@1 (18.29\% vs.\ 19.94\% and 20.86\%).
In pass@4, the gap to Power-SMC narrows to 0.25 percentage points (27.19\% vs.\ 27.44\%), while the gap to direct teacher sampling widens to 3.14 percentage points (27.19\% vs.\ 30.33\%).

As illustrated in Figure~\ref{fig:inference_pareto}, however, Power-SMC and direct teacher sampling consume 88,253.9 and 260,901.8 forward tokens per answer---50.6$\times$ and 149.7$\times$ the student's forward cost---and increase per-answer latency to 113.89 and 99.61 seconds, respectively.
Although direct teacher sampling processes more forward tokens than Power-SMC, its higher block-level batching parallelism yields lower wall-clock latency (99.61 vs.\ 113.89 seconds), showing that forward-token ratios cannot be equated directly with wall-clock speedups.
All figures in this subsection measure per-answer test-time inference cost; the one-time training cost is detailed in Appendix~\ref{app:train_compute}.

\input{resources/tab_inference_cost}

%% file: resources/fig_train_gpu.tex
\begin{figure}[htbp]
    \centering
    \begin{minipage}[t]{0.485\linewidth}
        \vspace{0pt}
        \centering
        \includegraphics[width=\linewidth]{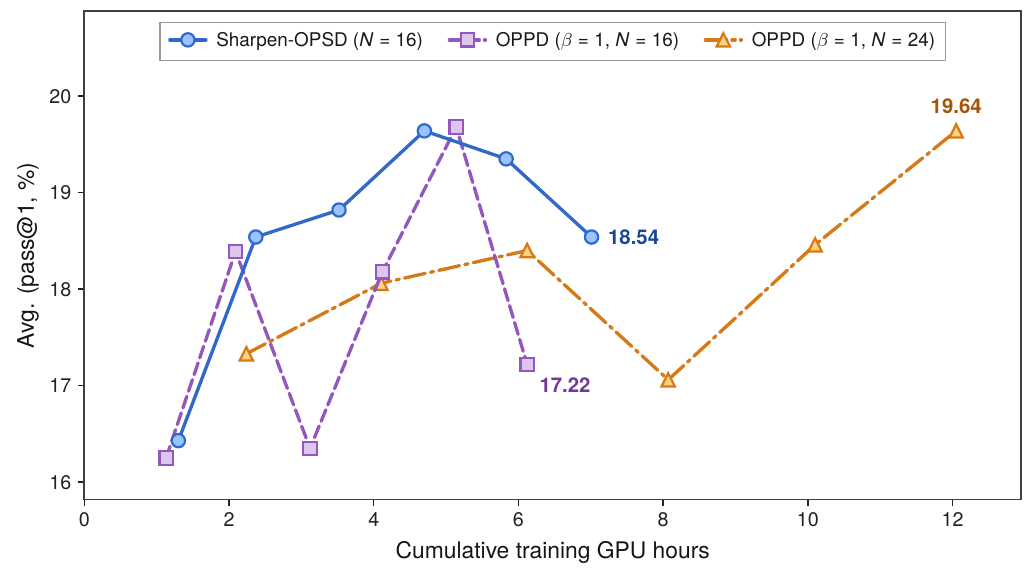}
        \caption{\textbf{Five-benchmark Avg.\ (pass@1) versus cumulative training GPU hours on Qwen3-4B-Base for 16-particle Sharpen-OPSD and 16- and 24-particle OPPD, with checkpoints at steps~50 to~300 and step-300 values annotated.} Sharpen-OPSD adds only 14.5\% GPU time over 16-particle OPPD while remaining smoother and consistently ahead of both OPPD configurations across the early-to-mid compute regime.}
        \label{fig:train_gpu}
    \end{minipage}\hfill%
    \input{resources/fig_train_teacher_budget}
\end{figure}

%% file: resources/fig_train_teacher_budget.tex
\begin{minipage}[t]{0.485\linewidth}
    \vspace{0pt}
    \centering
    \includegraphics[width=\linewidth]{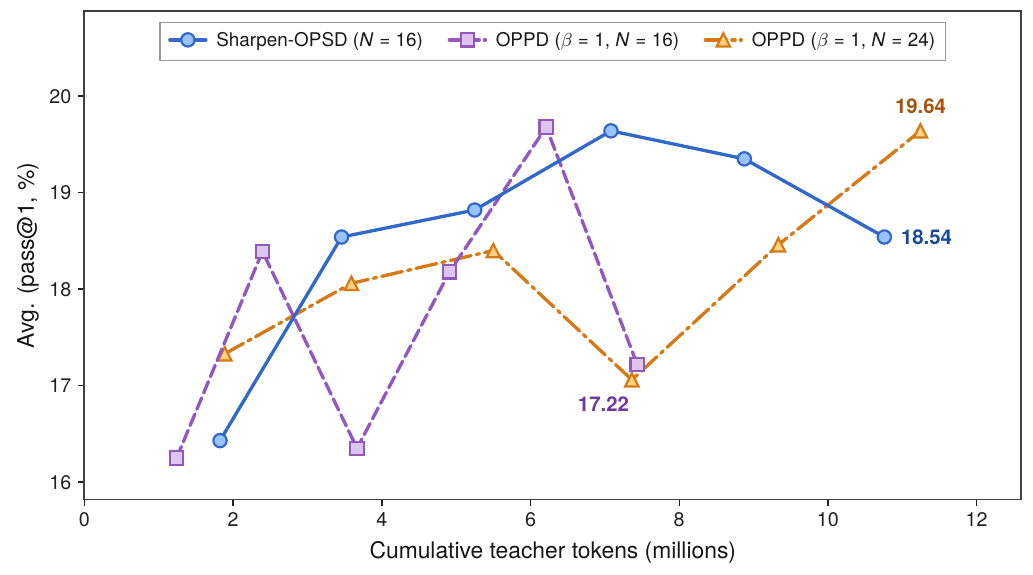}
    \caption{\textbf{Five-benchmark Avg.\ (pass@1) versus cumulative teacher tokens processed for the same runs as Figure~\ref{fig:train_gpu}, counting both student-block scoring and lookahead rollouts.} Although 16-particle Sharpen-OPSD and 24-particle OPPD consume similar teacher token budgets, Sharpen-OPSD saves more than 40\% in actual GPU hours.}
    \label{fig:train_teacher_budget}
\end{minipage}

%% file: resources/tab_inference_cost.tex
\begin{figure}[htbp]
    \centering
    \begin{minipage}[t]{0.55\linewidth}
        \vspace{0pt}
        \centering
        \begin{minipage}[c][0.445\linewidth][c]{\linewidth}
            \scriptsize
            \setlength{\tabcolsep}{2pt}
            \renewcommand{\arraystretch}{1.28}
            \begin{tabular*}{\linewidth}{@{\extracolsep{\fill}}lrrrrrr@{}}
                \toprule
                & \multicolumn{2}{c}{Avg.\ (\% $\uparrow$)} & & \multicolumn{3}{c}{Cost / ans.} \\
                \cmidrule(lr){2-3}\cmidrule(l){5-7}
                Method & pass@1 & pass@4 & Trunc. & Gen. & Fwd. & Sec \\
                \midrule
                Base ($\tau=1$) & 9.83 & 23.06 & 4.78\% & 1,004.9 & 1,702.8 & 18.36 \\
                Base ($\tau=0.25$) & 14.23 & 25.35 & 11.89\% & 1,169.7 & 1,783.0 & 20.06 \\
                Power-SMC & 19.94 & 27.44 & 18.72\% & 1,233.6 & 88,253.9 & 113.89 \\
                Direct teacher & \textbf{20.86} & \textbf{30.33} & 20.08\% & 1,366.9 & 260,901.8 & 99.61 \\
                Sharpen-OPSD & 18.29 & 27.19 & 10.38\% & 1,045.3 & 1,743.2 & 19.18 \\
                \bottomrule
            \end{tabular*}
        \end{minipage}
        \vspace{0.6\baselineskip}
        \captionof{table}{\textbf{Accuracy and per-answer inference cost on Qwen3-4B-Base across the 183 competition problems under a 3,072-token short-horizon decoding limit, with the highest accuracy per column in bold.} The Sharpen-OPSD student matches the forward cost of standard single-pass base sampling while substantially outperforming base decoding at both $\tau=1$ and $\tau=0.25$.}
        \label{tab:inference_cost}
    \end{minipage}\hfill%
    \input{resources/fig_inference_pareto}
\end{figure}

%% file: resources/fig_inference_pareto.tex
\begin{minipage}[t]{0.43\linewidth}
    \vspace{0pt}
    \centering
    \includegraphics[width=\linewidth]{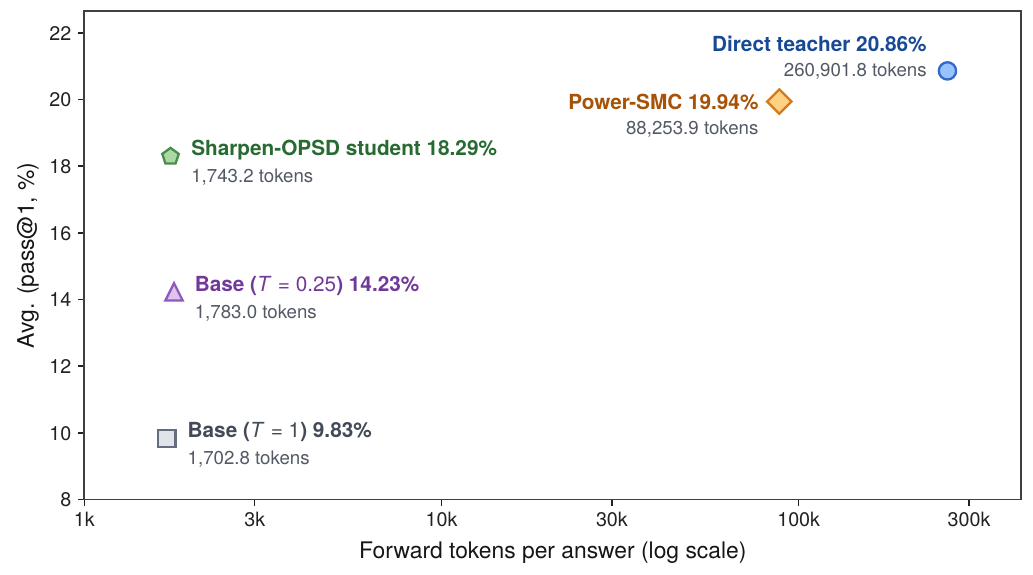}
    \caption{\textbf{Five-benchmark Avg.\ (pass@1) versus forward tokens per answer (log scale) under the 3,072-token decoding limit.} The Sharpen-OPSD student sits on the low-cost Pareto frontier, achieving the highest pass@1 among single-pass methods (1,700--1,800 forward tokens) with over 50$\times$ fewer forward tokens than test-time search.}
    \label{fig:inference_pareto}
\end{minipage}

%% file: sections/app_g_implementation.tex
\section{Implementation Details and Experimental Configuration}
\label{app:implementation}

Table~\ref{tab:implementation_details} summarizes the core training, algorithmic, and evaluation hyperparameters used by Sharpen-OPSD and all baselines under our unified training stack.

\input{resources/tab_implementation_details}

%% file: resources/tab_implementation_details.tex
\begin{table}[htbp]
    \centering
    \caption{\textbf{Summary of training, algorithmic, and evaluation hyperparameters for Sharpen-OPSD and all baselines under the unified training stack.} All methods share the same problem pool, optimizer setup, and single-pass test-time decoding protocol unless specified otherwise.}
    \label{tab:implementation_details}
    \small
    \begin{tabularx}{\textwidth}{l l >{\raggedright\arraybackslash}X}
        \toprule
        Category & Setting & Configuration \\
        \midrule
        \textbf{Sampling \& Data}
            & Training prompt pool & OpenR1-Math-220k (4,000 math problems) \\
            & Prompts / trajectories per step & $2$ / $16$ \\
        \midrule
        \textbf{Optimization}
            & Training steps & 300 steps for Sharpen-OPSD and OPPD; 375 nominal steps for GRPO \\
            & Optimizer / peak learning rate & 8-bit AdamW (full-parameter fine-tuning) / $5 \times 10^{-6}$ \\
            & Learning rate schedule & Linear warm-up for first 10 steps, constant thereafter \\
            & Weight decay / gradient clipping & $0.0$ / global $L_2$ clip $1.0$ \\
            & Numerical precision & \texttt{bfloat16} \\
        \midrule
        \textbf{Sharpen-OPSD}
            & Block size $B$ / exponent $\alpha$ & $B = 64$ / linearly ramped from $1$ to $4$ over first 20\% of steps, then fixed \\
            & Lookahead parameters $(H, R)$ & $H = 16$ tokens, $R = 2$ rollouts (sampled from frozen $q^\star(v\mid h)\propto p_T(v\mid h)^\alpha$, no gradient) \\
            & Resampling \& debiasing & Systematic resampling ($\kappa = 0.5$, residual weight correction) and mean-live length debiasing \\
            & Reference model & Frozen initial base model $p_T$ \\
        \midrule
        \textbf{Baselines}
            & GRPO & Group size $G = 16$, binary \texttt{\textbackslash boxed\{\}} reward, no PPO clipping, $\beta_{\mathrm{KL}} = 0$ \\
            & OPPD & Shares all hyperparameters with Sharpen-OPSD, with lookahead removed \\
        \midrule
        \textbf{Evaluation}
            & Decoding \& metrics & Single-pass autoregressive decoding, $\tau = 1.0$, top-$p = 1.0$, top-$k = 50$; 4 samples per problem for pass@1 and Avg. \\
            & Test length limits & 38,912 max generated tokens for Qwen3 models; 4,096 total context for Qwen2.5-Math-7B; 3,072 for short-horizon comparison \\
            & Benchmarks (183 problems) & AIME 2024 (30), AIME 2025 (30), AMC 2023 (40), AIME 2026 (30), SMT 2025 (53) \\
        \bottomrule
    \end{tabularx}
\end{table}